%% file: main.tex
\pdfoutput=1
\documentclass[10pt,twocolumn,letterpaper]{article}

\PassOptionsToPackage{table}{xcolor}
\usepackage[pagenumbers]{cvpr}

\usepackage{multirow}
\usepackage{pifont}
\usepackage[subtle]{savetrees}

\definecolor{cvprblue}{rgb}{0.21,0.49,0.74}
\usepackage[pagebackref,breaklinks,colorlinks,allcolors=cvprblue]{hyperref}

\input{macros}

\title{SSUP3R: Geometric 3D Vision That Surpasses Its Supervision}

\author{
Junyu Xie \qquad Tengda Han \qquad Viorica P\u{a}tr\u{a}ucean \qquad Maks Ovsjanikov\\[3pt]
Google DeepMind
}

\begin{document}
\input{paper_main}
\clearpage
\input{paper_supp}

\end{document}

%% file: macros.tex
\newcommand{\R}{\mathbb{R}}
\newcommand{\SO}{\mathrm{SO}}
\newcommand{\Sim}{\mathrm{Sim}}
\newcommand{\tr}{\mathrm{tr}}
\newcommand{\dd}{\mathrm{d}}
\newcommand{\parag}[1]{\par\vspace{2pt}\noindent\textbf{#1}}

%% file: paper_main.tex
\addtocontents{toc}{\protect\setcounter{tocdepth}{-1}}

\maketitle

\input{sections/00_abstract}
\input{sections/01_intro}

\input{sections/02_related}
\input{sections/05_method}
\input{sections/06_experiments}

\input{sections/07_discussion}

{
    \small\raggedbottom
    \bibliographystyle{ieeenat_fullname}
    \bibliography{refs}
}

%% file: sections/00_abstract.tex
\begin{abstract}
    We present a novel method for 3D reconstruction, which lifts image features into dense 3D pointmaps and two-view correspondences without relying on 3D ground truth, known camera intrinsics, or pre-trained 3D networks. To achieve this, we distill a self-calibrating multi-view solver operating on self-supervised 2D vision features into a two-view 3D reconstruction network. We further feed the trained network's correspondences back into the solver to close the loop. Crucially, we show that the resulting model far exceeds its own training signal, enabling dense depth reconstruction, two-view pose estimation and pairwise image correspondences with quality surpassing its initial multi-view teacher. Separately, we also show that in a wide range of indoor and outdoor benchmarks, classical 3D solvers already match or exceed published appearance-based self-supervised networks when many views are available, highlighting a blind spot in previous evaluations. Finally, we demonstrate that our approach yields stronger reconstruction and cross-domain transfer than rendering or photometric methods, and that our method outperforms both state-of-the-art self-supervised models and classical solvers by a wide margin, predicting accurate poses and dense depth from just two uncalibrated views while scaling with unlabeled video and encoder size.
\end{abstract}

%% file: sections/01_intro.tex
\section{Introduction}
\label{sec:intro}

\begin{figure}[!t]
\centering
\includegraphics[width=\columnwidth]{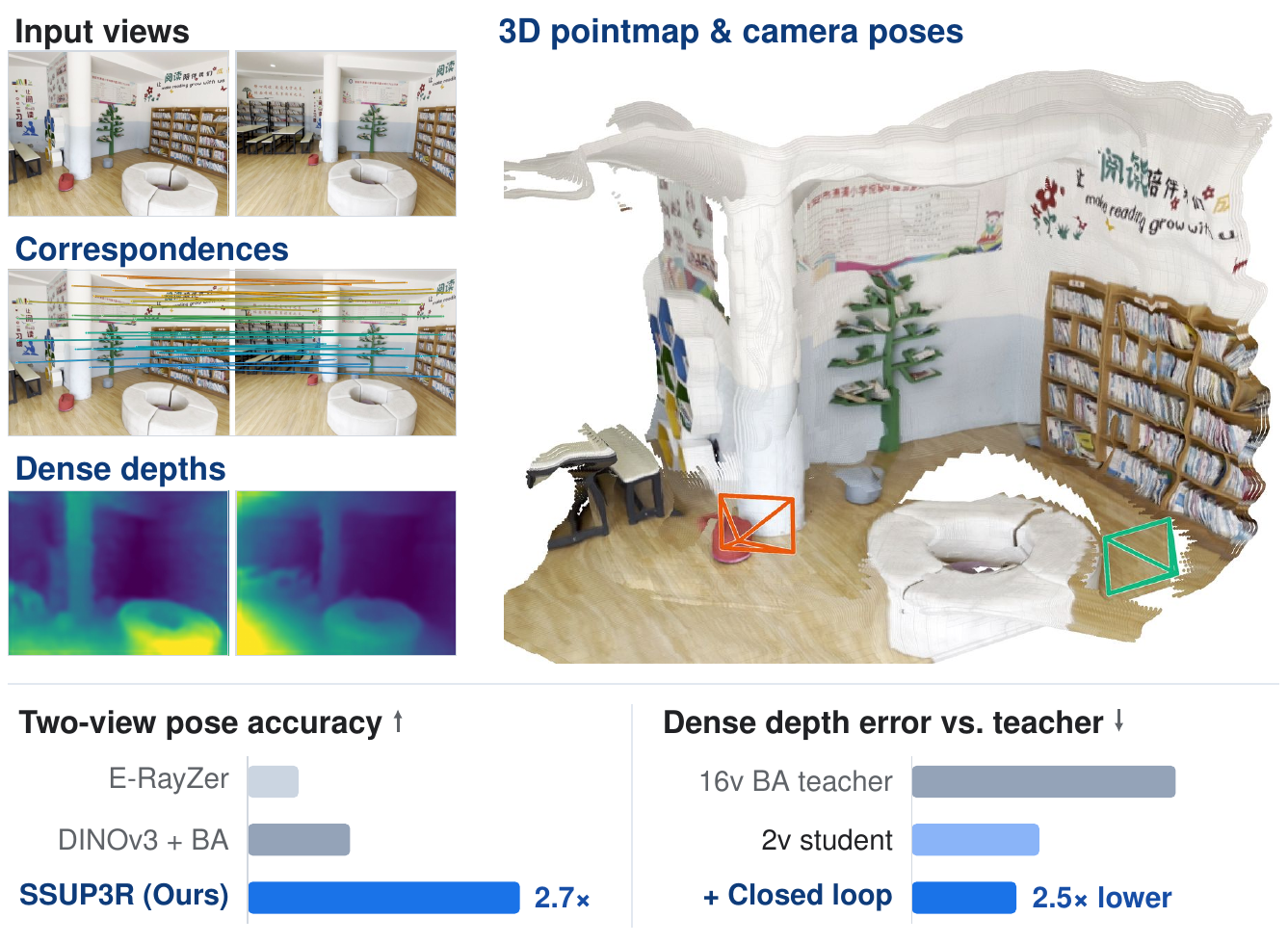}
\vspace{-1.7em}
\caption{Given two unposed, uncalibrated views, \textbf{SSUP3R}, \textit{trained without 3D ground truth or known camera intrinsics}, predicts cross-view correspondences, dense depth, and a 3D pointmap with both camera poses (top). Quantitatively (bottom), our approach outperforms appearance-based methods~\cite{zhao2026erayzer} and classical BA in two-view pose (\cref{tab:main_results}) and surpasses its 16-view BA teacher in dense depth, improving further via closed-loop refresh (\cref{tab:insights,tab:refresh}).}
\label{fig:teaser}
\vspace{-0.9em}
\end{figure}

Recovering 3D structure and camera motion from images is a fundamental problem in computer vision, with applications in robotics, augmented reality, and mapping. Structure-from-motion pipelines solve it through multi-view geometry~\cite{hartley2004multiple,schoenberger2016sfm,pan2024glomap}, yet require many overlapping views, yield sparse 3D points, and break down on wide-baseline image pairs. More recently, feed-forward geometric 3D foundation models such as DUSt3R~\cite{wang2024dust3r}, MASt3R~\cite{leroy2024mast3r}, VGGT~\cite{wang2025vggt}, and D4RT~\cite{zhang2026d4rt} have transformed 3D vision, predicting accurate camera poses and dense pointmaps directly from images. However, these models rely on millions of image pairs annotated with ground-truth 3D poses, depths, or SfM reconstructions, and even pose-free splatting variants inherit 3D-supervised weights~\cite{ye2025noposplat,huang2025spfsplat}. To avoid 3D annotations, recent self-supervised methods use image rendering or photometric warping losses~\cite{zhou2017sfmlearner,godard2019monodepth2,zhao2026erayzer,huang2026nas3r}. Pixel appearance, however, is an indirect and ambiguous proxy for 3D geometry that generalizes poorly across scene domains. Remarkably, we find that classical multi-view solvers with no learning at all already match or beat the best published self-supervised 3D networks when multiple views are available. Nevertheless, as highlighted above, their applicability is limited and their output is typically still noisy and sparse. Moreover, we observe that self-supervised vision features~\cite{oquab2024dinov2,simeoni2025dinov3} provide strong local cues but remain only partially 3D-aware~\cite{elbanani2024probing,seese3}.

\begin{figure*}[t]
\centering
\includegraphics[width=\textwidth]{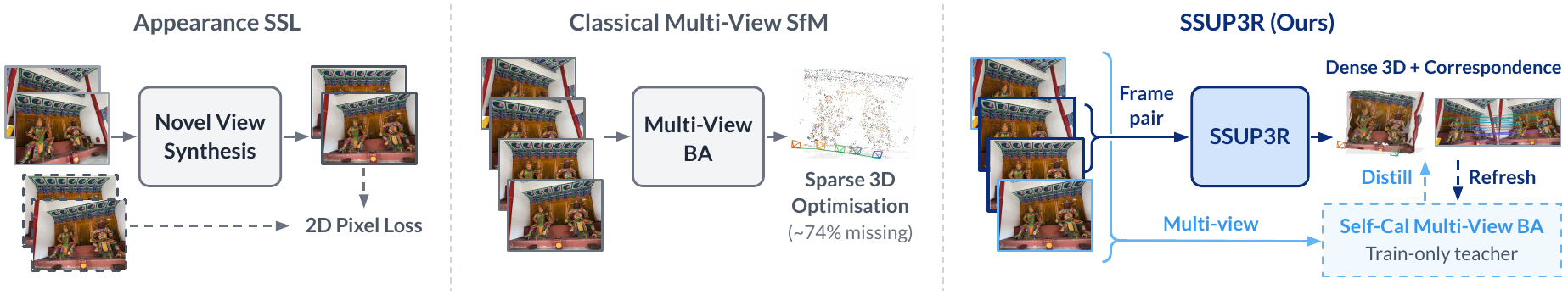}
\vspace{-1.9em}
\caption{\textbf{Comparison of three paradigms for 3D reconstruction without 3D ground truth.} \textbf{Left:}~\textbf{Appearance-based self-supervised learning} minimizes 2D pixel losses via novel view synthesis, entangling 3D geometry with lighting and appearance. \textbf{Middle:}~\textbf{Classical multi-view SfM} enforces geometric consistency via bundle adjustment (BA) without training, yet yields sparse reconstructions (leaving most pixels untracked) and often fails on wide-baseline pairs. \textbf{Right:}~\textbf{SSUP3R (ours)} distills a training-time, self-calibrating multi-view BA teacher into a feed-forward network that predicts dense 3D geometry, poses, and correspondences from an uncalibrated image pair, then refreshes the solver with learned matches to close the loop.}
\label{fig:paradigm}
\vspace{-0.3em}
\end{figure*}

In this paper, we show that these limitations can be lifted, and train a DUSt3R-style 3D model using only supervision provided by classical bundle adjustment without external 3D ground truth, known camera intrinsics, or pre-trained 3D or optical-flow networks. The core of our approach is closed-loop geometric distillation (\cref{fig:paradigm,fig:pipeline}): we use self-calibrating multi-view bundle adjustment to turn 2D correspondences from a purely self-supervised vision encoder~\cite{simeoni2025dinov3} into camera poses, focal lengths, and 3D tracks that supervise a two-view pointmap and correspondence network~\cite{wang2024dust3r}. Crucially, we show that the trained student can substantially surpass the multi-view solver that generated its training data. Trained only on sparse, noisy SfM pseudo-labels, the student succeeds where classical solvers fall short: it estimates accurate poses from just two uncalibrated views and predicts dense depth even at pixels left untracked by the solver. Even on tracked points, the student's predictions are closer to ground truth than the solver's initial estimates. Moreover, we demonstrate that closing the loop by feeding the network's learned correspondences back into the solver to refine the supervision yields further performance gains. The resulting framework, SSUP3R (pronounced ``super''), outperforms published appearance-based self-supervised methods and surpasses its own multi-view teacher while reconstructing accurate poses and dense depth from just two uncalibrated views (\cref{fig:teaser}).

\vspace{2pt} \noindent
Our key contributions are as follows:
\begin{itemize}[itemsep=2pt]
    \item We establish a consistent evaluation protocol and show that multi-view bundle adjustment solvers match or outperform published self-supervised 3D reconstruction methods across a broad range of indoor and outdoor benchmarks, highlighting a key gap in prior evaluations.
    \item We demonstrate that \textit{geometric} supervision, largely overlooked in recent self-supervised feed-forward 3D models, effectively trains a two-view reconstruction model without relying on external ground-truth annotations.
    \item Crucially, we show that the trained student outperforms its teacher in geometric accuracy and that closing the loop further improves both the supervision and the student model. Put differently, initial pseudo-label quality is not an upper bound on final model accuracy.
\end{itemize}
Our code will be released upon publication.

%% file: sections/02_related.tex
\section{Related Work}
\label{sec:related}

\parag{Feed-forward 3D models and supervision provenance.}
Feed-forward 3D transformers such as DUSt3R~\cite{wang2024dust3r}, MASt3R~\cite{leroy2024mast3r}, Reloc3r~\cite{dong2025reloc3r}, VGGT~\cite{wang2025vggt}, and D4RT~\cite{zhang2026d4rt} regress 3D pointmaps and/or camera poses directly from images. These models are trained on millions of posed RGB-D, synthetic, or SfM scenes, while CroCo~v2~\cite{weinzaepfel2023crocov2} pretraining pairs are likewise mined via ground-truth 3D overlap. To reduce annotation cost, VGGT-$\Omega$~\cite{wang2026vggtomega} mixes 3D supervision with unlabeled video, while SelfEvo~\cite{huang2026selfevo}, Test3R~\cite{yuan2025test3r}, and GIM~\cite{shen2024gim} adapt 3D-supervised seed models on unposed video. Pose-free splatting pipelines such as NoPoSplat~\cite{ye2025noposplat} (which uses ground-truth target poses), SPFSplat~\cite{huang2025spfsplat}, SPFSplatV2~\cite{huang2025spfsplatv2}, and PF3plat~\cite{hong2024pf3plat} still initialize from MASt3R or other supervised priors. By contrast, SSUP3R initializes solely from a 2D self-supervised encoder~\cite{simeoni2025dinov3} and trains all geometric layers from scratch without 3D ground truth.

\parag{Appearance-based self-supervised 3D learning.}
Classical ego-motion methods~\cite{zhou2017sfmlearner,godard2019monodepth2,sun2023dynamodepth,zhao2023gasmono} train depth and pose networks via photometric warping with known intrinsics, while web-video extensions~\cite{hariat2026ss3d} jointly estimate intrinsics; both suffer from rotation--translation ambiguities under handheld motion~\cite{szeliski1997shape}. Pose-free view-synthesis models avoid 3D labels by rendering held-out views (\cref{fig:paradigm}, left), either from latent fields (e.g., RUST~\cite{sajjadi2023rust}, RayZer~\cite{jiang2025rayzer}, XFactor~\cite{mitchel2026xfactor}, and IRIS~\cite{qiao2026iris}) or from explicit Gaussian or point primitives (e.g., SelfSplat~\cite{kang2025selfsplat}, Pensieve~\cite{wang2025pensieve}, E-RayZer~\cite{zhao2026erayzer}, and NAS3R~\cite{huang2026nas3r}). Most closely related, \textit{a concurrent work} {Rethinking Asymmetry}~\cite{kang2026asymmetry} masks views only in 3D representation space and aligns sparse-to-dense features with a frozen 2D encoder. Across these methods, pixel rendering still entangles geometry with lighting and domain appearance, degrading zero-shot transfer and direct depth accuracy. Rather than minimizing photometric or rendering losses, SSUP3R trains solely on certified geometric bundle-adjustment targets.

\begin{figure*}[!t]
\centering
\includegraphics[width=\textwidth]{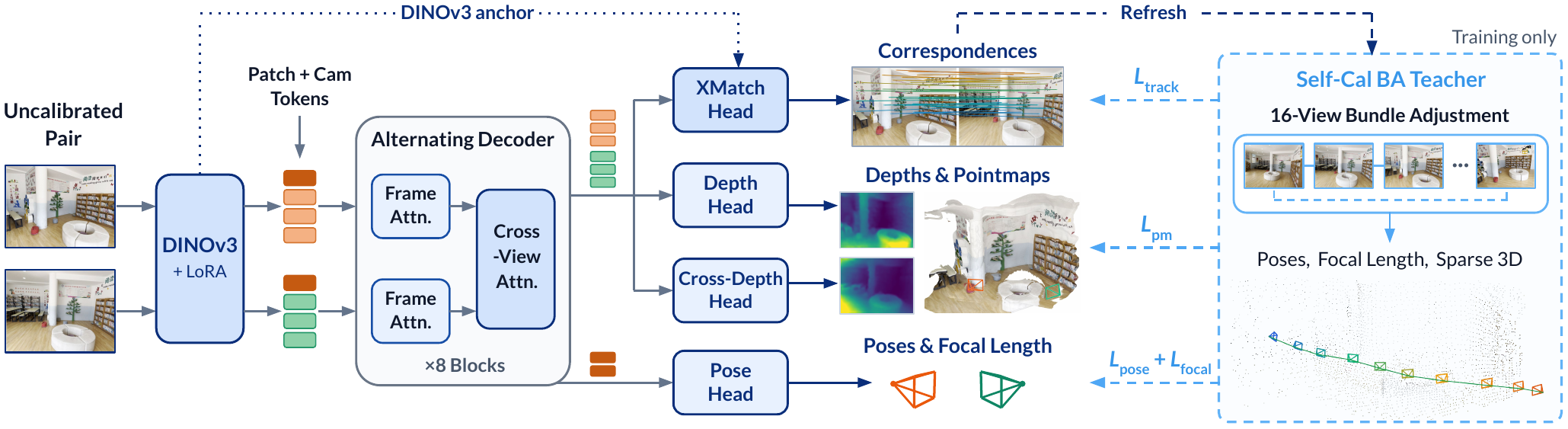}
\vspace{-1.8em}
\caption{\textbf{SSUP3R distills an uncalibrated multi-view BA teacher into a two-view student and closes the loop via refined matches.} \textbf{Left: Two-View Student.} Given uncalibrated images $(I_A, I_B)$, DINOv3 with top-block LoRA feeds patch and camera tokens into a dual-stream cross-attention decoder. Four heads (\emph{XMatch}, \emph{Depth}, \emph{Cross-Depth}, and \emph{Pose}) predict anchored correspondences, depths and pointmaps, and poses with focal lengths. \textbf{Right: Training-Only Teacher.} Self-calibrating 16-view BA recovers poses, focal lengths, and sparse tracks to supervise the four losses. Refreshing BA with student \emph{XMatch} correspondences closes the loop.}
\label{fig:pipeline}
\vspace{-0.3em}
\end{figure*}

\parag{Classical multi-view solvers and geometric self-supervision.}
Classical SfM systems (\cref{fig:paradigm}, middle), such as COLMAP~\cite{schoenberger2016sfm} and GLOMAP~\cite{pan2024glomap}, recover accurate poses, self-calibrated focal lengths~\cite{triggs1997autocalibration,mendonca1999selfcal,hartley2004multiple}, and sparse tracks from 2D correspondences~\cite{arandjelovic2012rootsift} without training. Because they rely on sparse keypoints, these solvers leave most pixels untracked and often fail on wide-baseline pairs. Without relying on handcrafted descriptors, 3D-supervised matchers~\cite{sarlin2020superglue,lindenberger2023lightglue,sun2021loftr,chen2022aspanformer,edstedt2024roma,barroso2024mickey}, or pose probes~\cite{seese3}, 2D self-supervised encoders~\cite{caron2021dino,oquab2024dinov2,simeoni2025dinov3} and diffusion features~\cite{tang2023dift,tumanyan2024dinotracker,elbanani2024probing} provide dense semantic correspondences. Earlier geometric self-supervised methods used offline SfM~\cite{klodt2018supervising} or alternating pose-graph optimization~\cite{yang2021sgp} to train calibrated ego-motion networks or 2D descriptors. Unlike those calibrated pipelines, SSUP3R couples self-calibrating multi-view bundle adjustment on 2D features with a two-view transformer for pointmaps and sub-pixel matching, closing the loop without relying on 3D priors.

%% file: sections/05_method.tex
\section{Closed-Loop Geometric Distillation}
\label{sec:method}

SSUP3R learns feed-forward two-view 3D reconstruction from unposed clips of static scenes. Neither pseudo-label generation nor training uses 3D ground truth, known intrinsics, or models pretrained for 3D geometry, depth, or optical flow. Only the 2D self-supervised DINOv3 encoder~\cite{simeoni2025dinov3} is pretrained, while all decoder blocks, prediction heads, and low-rank adapters start from random or zero initialization. As illustrated in \cref{fig:pipeline}, SSUP3R couples a self-calibrating multi-view teacher (\cref{sec:method:teacher}) with a two-view student (\cref{sec:method:arch}) via closed-loop distillation (\cref{sec:method:loop}).

\subsection{Self-Calibrating Multi-View Teacher}
\label{sec:method:teacher}
Raw 2D correspondences alone provide no camera poses, intrinsics, or 3D structure. To generate geometric supervision from each unposed clip without 3D ground truth, our multi-view teacher (\cref{fig:pipeline}, right) performs uncalibrated SfM in the following steps:
\parag{Sub-pixel multi-view tracks.} To establish sub-pixel point tracks across each clip, we match frame pairs at varying temporal strides using frozen DINOv3 patch tokens. Dual-softmax extracts mutual correspondences, and local soft-argmax refines them beyond the patch grid. We then merge cycle-consistent matches into multi-view tracks and propagate them across views using local affine Jacobians.

\parag{Self-calibration and registration.} To recover camera intrinsics and poses across the clip, we model centered pinhole cameras with a shared focal length $f_{\text{BA}}$ and initialize it from pairwise fundamental matrices via essential-matrix self-calibration~\cite{mendonca1999selfcal}. Using this focal estimate, we solve a seed pair with five-point RANSAC~\cite{nister2004fivepoint,fischler1981ransac} to triangulate initial 3D tracks and incrementally register the remaining frames via PnP~\cite{ke2017ap3p}, falling back to two-view scale chaining when needed.

\parag{Bundle adjustment, densification, and certification.} To jointly refine camera poses, $\log f_{\text{BA}}$, and 3D points, we run robust bundle adjustment on confidence-weighted reprojection error, stabilizing coupled focal and translation estimates~\cite{hartley2004multiple}. To expand scene coverage, we then densify the tracks via multi-view epipolar search over pixels missed by sparse matching. Finally, to ensure reliable supervision, we \emph{certify} cameras and pairs based on inlier count, reprojection error, relative baseline, and parallax, leaving uncertified pairs with zero training gradient.

\subsection{Two-View Student Network}
\label{sec:method:arch}
While the teacher requires a clip of $16$ overlapping frames, the student network runs in a single feed-forward pass on just \emph{two} uncalibrated images $(I_A, I_B)$. Multi-layer DINOv3 patch tokens (with LoRA adaptation on the top encoder blocks) are fused, concatenated with learnable camera tokens, and processed by a transformer with alternating cross-view and intra-frame attention (\cref{fig:pipeline}, left). Symmetric passes on $(I_A, I_B)$ and $(I_B, I_A)$ yield three outputs:
\parag{Camera pose and focal length.} An MLP head applied to the camera tokens predicts the relative similarity transform $(R_{AB}, t_{AB}, s_{AB}) \in \Sim(3)$ alongside per-image focal lengths $(\hat f_A, \hat f_B)$, enabling uncalibrated inference.
\parag{Dense 3D pointmaps.} Two DPT heads regress per-pixel 3D pointmaps $(X_A^A, X_B^A)$ expressed in camera $A$'s frame, together with positive confidence maps $(C_A^A, C_B^A)$~\cite{wang2024dust3r}.
\parag{Feature-anchored cross-matcher (\textit{XMatch}).} Raw 2D DINOv3 matching lacks cross-view context and is quantized to the patch grid, whereas an unconstrained learned matcher can collapse onto self-consistent errors. To inject cross-view context without drifting from 2D priors, a zero-initialized head predicts a $\tanh$-bounded residual from the cross-attended tokens and adds it to each normalized DINOv3 token, keeping the refined feature within a $30^\circ$ angular cone of the original. These anchored features then pass through dual-softmax coarse matching~\cite{sun2021loftr} and local refinement to yield sub-pixel correspondences.

\subsection{Training and Inference}
\label{sec:method:loop} 
Training in this teacher-student pipeline proceeds in two stages: (i) direct teacher supervision and (ii) closed-loop supervision.

\parag{Stage I: Direct teacher supervision.}
On certified pairs drawn from the clip, we project the teacher's inlier 3D tracks into sparse depth and pointmap targets and directly supervise the student with four losses:
\begin{equation}
\mathcal{L} = \lambda_{\text{pm}}\mathcal{L}_{\text{pm}} + \lambda_{\text{pose}}\mathcal{L}_{\text{pose}} + \lambda_{\text{track}}\mathcal{L}_{\text{track}} + \lambda_{\text{focal}}\mathcal{L}_{\text{focal}}
\label{eq:total_loss}
\end{equation}
Here, $\lambda_*$ are the corresponding loss weights, and $\mathcal{L}_{\text{pm}}$ denotes a scale-normalized, confidence-weighted 3D pointmap regression loss following~\cite{wang2024dust3r}. It is evaluated only over pixels with valid teacher tracks ($\Omega_V$), leaving untracked pixels unpenalized so that complete, smooth surface geometry emerges naturally through the shared DINOv3 backbone and convolutional DPT heads. $\mathcal{L}_{\text{pose}}$ supervises both the relative pose $(R_{AB}, t_{AB})$ and scale $s_{AB}$ against the teacher's gauge-normalized target. $\mathcal{L}_{\text{track}}$ supervises the coarse log-likelihood and sub-pixel coordinates predicted by \textit{XMatch} on visible 3D tracks, while $\mathcal{L}_{\text{focal}}$ applies a Huber loss on $\log(\hat f / f_{\text{BA}})$. Each term follows standard practice (with full definitions in Sup. Mat.), and training relies solely on these four geometric objectives without photometric losses or smoothness regularizers.

\parag{Stage II: Closed-loop supervision.}
After Stage~I, the student's cross-view \textit{XMatch} head produces substantially cleaner sub-pixel correspondences across wider baselines than those from frozen 2D DINOv3 features. In Stage~II, we therefore replace DINOv3 matching inside the teacher (\cref{sec:method:teacher}) with correspondences from the Stage~I student prediction, re-run bundle adjustment across the training clips, and continue training on the refreshed pseudo-labels. All solver thresholds and loss weights remain unchanged.

\parag{Two-view inference.}
At test time, given \emph{two} uncalibrated images, SSUP3R outputs dense depth and 3D pointmaps in a single forward pass. Relative pose can be obtained in two ways: (i) direct readout from the pose head (solver-free); (ii) geometric post-refinement (default), which recovers the pose in 2D pixel space from the predicted focal lengths, pointmaps, and sub-pixel matches via five-point and PnP solvers, avoiding the centroid bias of 3D--3D Umeyama alignment.

\parag{Multi-view inference.}
Because SSUP3R is a two-view model, multi-view inference (e.g., on ten frames) aggregates pairwise predictions. Mirroring the two-view setup, poses are obtained from these pairs in two ways: (i) pose synchronization over the pose-head outputs (solver-free); (ii) self-calibrating bundle adjustment on pairwise correspondences (post-refinement, default) to yield globally consistent poses. For depth, pairwise predictions are merged via confidence-weighted star-graph fusion~\cite{wang2024dust3r}. In both two-view and multi-view modes, known intrinsics $K$ can be optionally supplied without retraining.

%% file: sections/06_experiments.tex
\section{Experiments}
\label{sec:experiments}
\input{sections/06a_main_results}

\input{sections/06b_analysis}

%% file: sections/06a_main_results.tex
\newlength{\camkw}
\settowidth{\camkw}{\small No $K$}
\newcommand{\camkpair}[2]{\makebox[\camkw][r]{#1}\hspace{2.2pt}/\hspace{2.2pt}\makebox[\camkw][l]{#2}}

In this section, we first outline our experimental setup and implementation details (\cref{sec:exp:setup}) and then compare SSUP3R against classical solvers (\cref{sec:exp:classical}) and appearance-based self-supervised methods (\cref{sec:exp:geometry_vs_appearance}). Finally, we analyze how the student surpasses its teacher (\cref{sec:exp:student_vs_teacher}) and examine the effects of closed-loop refinement and scaling (\cref{sec:exp:loop_and_scaling}). Comprehensive ablations and further analysis are provided in the Sup. Mat.

\begin{table*}[!t]
\centering
\caption{\textbf{Two-view and multi-view camera pose estimation.}  \textbf{Bold} marks the best uncalibrated zero-3D-GT result per column, and $^\dagger$ denotes in-domain evaluation on held-out test scenes (all other entries are zero-shot). SSUP3R is trained on a 3-dataset mix (ScanNet, RE10K, and DL3DV).}
\vspace{-0.7em}
\label{tab:main_results}
\small
\resizebox{\textwidth}{!}{%
\setlength{\tabcolsep}{6pt}
\begin{tabular}{lccccccccc}
\toprule
 & & & \multicolumn{3}{c}{\textbf{2-View Pose (AUC@$20^\circ \uparrow$)}} & \multicolumn{4}{c}{\textbf{10-View Relative Pose (RPA@$5^\circ \uparrow$)}} \\
\cmidrule(lr){4-6} \cmidrule(lr){7-10}
Method & Zero 3D GT & \multirow{-2}{*}[-0.25ex]{\shortstack{Cam. Intrin. \ $K$\\{\scriptsize (train / inference)}}} & RE10K & ACID & ScanNet-1500 & DL3DV & ScanNet++ & 7-Scenes & ScanNetv2 \\
\midrule
\multicolumn{10}{l}{\emph{3D-supervised references}} \\
SuperPoint~\cite{detone2018superpoint} + SuperGlue~\cite{sarlin2020superglue} & \ding{55} & \camkpair{$+K$}{$+K$} & $67.1$ & $63.6$ & $51.8^\dagger$ & --- & --- & --- & --- \\
LoFTR-DS~\cite{sun2021loftr} & \ding{55} & \camkpair{$+K$}{$+K$} & $57.9$ & $67.6$ & $57.6^\dagger$ & --- & --- & --- & --- \\
DUSt3R-512~\cite{wang2024dust3r} & \ding{55} & \camkpair{$+K$}{No $K$} & $70.2$ & $47.0$ & $63.6$ & $94.0$ & $32.1^\dagger$ & $62.5$ & $41.7$ \\
\textcolor{black!70}{$\hookrightarrow$ DUSt3R-512 (calibrated)} & \textcolor{black!70}{\ding{55}} & \textcolor{black!70}{\camkpair{$+K$}{$+K$}} & \textcolor{black!70}{$80.3$} & \textcolor{black!70}{$57.7$} & \textcolor{black!70}{$71.6$} & \textcolor{black!70}{$95.7$} & \textcolor{black!70}{$38.7^\dagger$} & \textcolor{black!70}{$63.2$} & \textcolor{black!70}{$45.1$} \\
VGGT~\cite{wang2025vggt} & \ding{55} & \camkpair{$+K$}{No $K$} & $62.3$ & $59.4$ & $75.7^\dagger$ & $99.6^{\dagger}$ & $40.7$ & $66.5$ & $45.8^\dagger$ \\
\midrule
\multicolumn{10}{l}{\emph{Appearance-based self-supervised methods}} \\
Pensieve~\cite{wang2025pensieve} (RE10K) & \ding{51} & \camkpair{No $K$}{No $K$} & $52.5^\dagger$ & $32.3$ & $\phantom{0}5.0$ & --- & --- & --- & --- \\
SelfSplat~\cite{kang2025selfsplat} (RE10K) & \ding{51} & \camkpair{$+K$}{$+K$} & $27.4^\dagger$ & $38.3$ & $\phantom{0}1.9$ & --- & --- & --- & --- \\
NAS3R~\cite{huang2026nas3r} (RE10K) & \ding{51} & \camkpair{No $K$}{No $K$} & $64.9^\dagger$ & $50.1$ & $\phantom{0}8.8$ & $\phantom{0}3.5$ & $\phantom{0}0.3$ & $\phantom{0}3.3$ & $\phantom{0}0.5$ \\
E-RayZer~\cite{zhao2026erayzer} (DL3DV) & \ding{51} & \camkpair{No $K$}{No $K$} & $43.8$ & $34.4$ & $\phantom{0}8.6$ & $72.0^\dagger$ & $\phantom{0}7.7$ & $38.8$ & $12.3$ \\
E-RayZer~\cite{zhao2026erayzer} (7-dataset mix) & \ding{51} & \camkpair{No $K$}{No $K$} & $53.8^\dagger$ & $42.3^\dagger$ & $11.2$ & $59.9^\dagger$ & $\phantom{0}5.7$ & $26.0$ & $\phantom{0}9.7$ \\
Rethinking Asym.~\cite{kang2026asymmetry} (DL3DV) & \ding{51} & \camkpair{No $K$}{No $K$} & $70.3$ & $47.9$ & $42.1$ & $79.7^\dagger$ & $12.2$ & $47.7$ & $17.3$ \\
\midrule
\multicolumn{10}{l}{\emph{Classical and 2D-feature geometric solvers}} \\
COLMAP 4.0.4~\cite{schoenberger2016sfm} (inc.\ SfM) & \ding{51} & \camkpair{---}{No $K$} & --- & --- & --- & $65.2$ & $\phantom{0}7.1$ & $45.1$ & $22.8$ \\
GLOMAP 4.0.4~\cite{pan2024glomap} (global SfM) & \ding{51} & \camkpair{---}{No $K$} & --- & --- & --- & $70.1$ & $20.7$ & $54.9$ & $28.6$ \\
RootSIFT~\cite{arandjelovic2012rootsift} + Self-Cal BA & \ding{51} & \camkpair{---}{No $K$} & $41.2$ & $43.6$ & $13.6$ & $69.9$ & $24.1$ & $55.7$ & $28.7$ \\
\textcolor{black!70}{$\hookrightarrow$ RootSIFT + Calib BA} & \textcolor{black!70}{\ding{51}} & \textcolor{black!70}{\camkpair{---}{$+K$}} & \textcolor{black!70}{$45.9$} & \textcolor{black!70}{$47.1$} & \textcolor{black!70}{$12.3$} & \textcolor{black!70}{$76.9$} & \textcolor{black!70}{$28.7$} & \textcolor{black!70}{$57.2$} & \textcolor{black!70}{$32.2$} \\
DINOv3-L~\cite{simeoni2025dinov3} + Self-Cal BA & \ding{51} & \camkpair{---}{No $K$} & $44.6$ & $42.4$ & $22.6$ & $61.0$ & $\phantom{0}8.7$ & $42.6$ & $20.3$ \\
\textcolor{black!70}{$\hookrightarrow$ DINOv3-L + Calib BA} & \textcolor{black!70}{\ding{51}} & \textcolor{black!70}{\camkpair{---}{$+K$}} & \textcolor{black!70}{$51.3$} & \textcolor{black!70}{$46.4$} & \textcolor{black!70}{$26.4$} & \textcolor{black!70}{$64.6$} & \textcolor{black!70}{$11.8$} & \textcolor{black!70}{$47.7$} & \textcolor{black!70}{$23.5$} \\
\midrule
\multicolumn{10}{l}{\emph{SSUP3R: Closed-loop distillation of self-calibrating bundle adjustment (Ours)}} \\
\textbf{SSUP3R (ViT-H+)} (post-refine.) & \ding{51} & \camkpair{No $K$}{No $K$} & $\mathbf{70.7}^\dagger$ & $\mathbf{54.2}$ & $\mathbf{60.2}^\dagger$ & $\mathbf{84.1}^\dagger$ & $\mathbf{32.4}$ & $\mathbf{60.9}$ & $\mathbf{40.8}^\dagger$ \\
\textcolor{black!75}{$\hookrightarrow$ SSUP3R (ViT-H+) (solver-free)} & \textcolor{black!75}{\ding{51}} & \textcolor{black!75}{\camkpair{No $K$}{No $K$}} & \textcolor{black!75}{$68.9^\dagger$} & \textcolor{black!75}{$44.4$} & \textcolor{black!75}{$57.3^\dagger$} & \textcolor{black!75}{$40.6^\dagger$} & \textcolor{black!75}{$\phantom{0}6.8$} & \textcolor{black!75}{$28.9$} & \textcolor{black!75}{$19.7^\dagger$} \\
\textcolor{black!70}{$\hookrightarrow$ SSUP3R (ViT-H+) (calibrated)} & \textcolor{black!70}{\ding{51}} & \textcolor{black!70}{\camkpair{No $K$}{$+K$}} & \textcolor{black!70}{$80.9^\dagger$} & \textcolor{black!70}{$65.0$} & \textcolor{black!70}{$63.2^\dagger$} & \textcolor{black!70}{$87.0^\dagger$} & \textcolor{black!70}{$38.8$} & \textcolor{black!70}{$59.9$} & \textcolor{black!70}{$44.4^\dagger$} \\
\bottomrule
\end{tabular}}
\end{table*}

\begin{table*}[!t]
\centering
\caption{\textbf{Same-training-data camera pose comparison.} None of the methods rely on 3D ground truth. \textbf{Bold} marks the best uncalibrated result per block; $^\dagger$ denotes in-domain evaluation on held-out test scenes (all other entries are zero-shot).}
\vspace{-0.7em}
\label{tab:same_data}
\small
\resizebox{\textwidth}{!}{%
\setlength{\tabcolsep}{6pt}
\begin{tabular}{lccccccccc}
\toprule
 & & & \multicolumn{3}{c}{\textbf{2-View Pose (AUC@$20^\circ \uparrow$)}} & \multicolumn{4}{c}{\textbf{10-View Relative Pose (RPA@$5^\circ \uparrow$)}} \\
\cmidrule(lr){4-6} \cmidrule(lr){7-10}
Method & \multirow{-2}{*}[0.3ex]{\shortstack{Training\\Data}} & \multirow{-2}{*}[-0.25ex]{\shortstack{Cam.\ Intrin.\ $K$\\{\scriptsize (train / inference)}}} & RE10K & ACID & ScanNet-1500 & DL3DV & ScanNet++ & 7-Scenes & ScanNetv2 \\
\midrule
Pensieve~\cite{wang2025pensieve} & \multirow{4}{*}{RE10K} & \camkpair{No $K$}{No $K$} & $52.5^\dagger$ & $32.3$ & $\phantom{0}5.0$ & --- & --- & --- & --- \\
SelfSplat~\cite{kang2025selfsplat} & & \camkpair{$+K$}{$+K$} & $27.4^\dagger$ & $38.3$ & $\phantom{0}1.9$ & --- & --- & --- & --- \\
NAS3R~\cite{huang2026nas3r} & & \camkpair{No $K$}{No $K$} & $64.9^\dagger$ & $\mathbf{50.1}$ & $\phantom{0}8.8$ & $\phantom{0}3.5$ & $\phantom{0}0.3$ & $\phantom{0}3.3$ & $\phantom{0}0.5$ \\
\textbf{SSUP3R (ViT-L)} (post-refine.) & & \camkpair{No $K$}{No $K$} & $\mathbf{65.8}^\dagger$ & $45.7$ & $\mathbf{36.1}$ & $\mathbf{80.6}$ & $\mathbf{19.6}$ & $\mathbf{52.5}$ & $\mathbf{34.0}$ \\
\midrule
E-RayZer~\cite{zhao2026erayzer} & \multirow{3}{*}{DL3DV} & \camkpair{No $K$}{No $K$} & $43.8$ & $34.4$ & $\phantom{0}8.6$ & $72.0^\dagger$ & $\phantom{0}7.7$ & $38.8$ & $12.3$ \\
Rethinking Asym.~\cite{kang2026asymmetry} & & \camkpair{No $K$}{No $K$} & $\mathbf{70.3}$ & $47.9$ & $\mathbf{42.1}$ & $79.7^\dagger$ & $12.2$ & $47.7$ & $17.3$ \\
\textbf{SSUP3R (ViT-L)} (post-refine.) & & \camkpair{No $K$}{No $K$} & $65.1$ & $\mathbf{48.8}$ & $\mathbf{42.1}$ & $\mathbf{81.7}^\dagger$ & $\mathbf{18.6}$ & $\mathbf{54.2}$ & $\mathbf{34.7}$ \\
\bottomrule
\end{tabular}}
\end{table*}

\begin{figure}[!t]
\centering
\includegraphics[width=\columnwidth,clip]{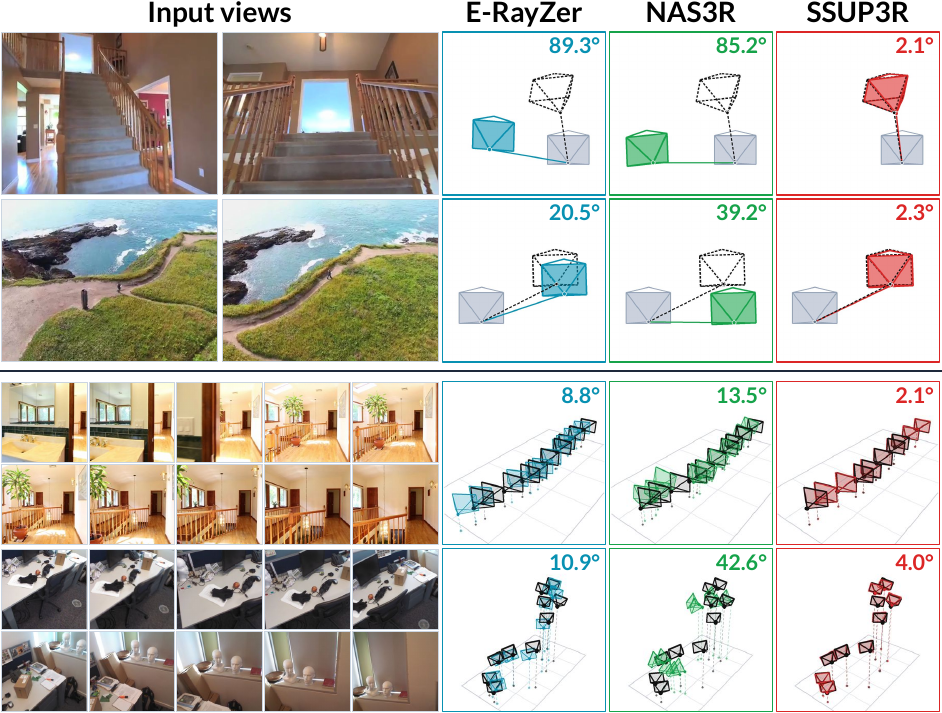}
\vspace{-1.8em}
\caption{\textbf{SSUP3R recovers accurate two-view poses (top) and ten-view trajectories (bottom) where appearance-based baselines drift.} Ground truth is shown in black, and corner values report pose error $\max(\text{R-err}, \text{t-err})$.}
\label{fig:pose_qual}
\end{figure}

\subsection{Implementation Details}
\label{sec:exp:setup}

\vspace{2pt}
\parag{Training setup.} We train the two-view SSUP3R model on unposed $16$-frame $480{\times}640$ clips without known intrinsics $K$, 3D ground truth, or pretrained 3D, depth, or flow priors. Our default ViT-H+ model is trained for $16$k steps (batch size $32$) on a $1{:}1{:}1$ mixture of ScanNet~\cite{dai2017scannet}, RE10K~\cite{zhou2018stereo}, and DL3DV~\cite{ling2024dl3dv} clips.
Same-data ViT-L specialists (\cref{tab:same_data,tab:same_data_depth}) are trained solely on RE10K ($24$k steps, batch size $16$) or DL3DV ($8$k steps, batch size $64$). Each run optimizes rank-$16$ LoRA adapters on the top DINOv3~\cite{simeoni2025dinov3} blocks together with an $8$-block decoder under \cref{eq:total_loss} ($\lambda_{\text{pm}} = \lambda_{\text{pose}} = \lambda_{\text{track}} = \lambda_{\text{focal}} = 1$), using AdamW with a learning rate of $1.5{\times}10^{-4}$, a cosine schedule, weight decay of $0.05$, and an EMA decay of $0.996$.

\vspace{2pt}
\parag{Camera evaluation setup.} We evaluate camera pose on both two-view (RE10K, ACID~\cite{liu2021infinitenature}, and ScanNet-1500~\cite{sarlin2020superglue}) and ten-view (DL3DV, ScanNet++~\cite{yeshwanth2023scannetpp}, 7-Scenes~\cite{shotton2013scenes}, and ScanNetv2) benchmarks. Across two-view and ten-view setups, SSUP3R is evaluated at $480{\times}640$ without input intrinsics $K$ unless specified, in both its post-refined (default) and solver-free modes. On the same benchmark splits, classical solvers use the $480{\times}640$ images, while other re-evaluated baselines apply their official test-time preprocessing and intrinsics settings. For two-view evaluation, multi-view networks such as E-RayZer~\cite{zhao2026erayzer} receive unpadded image pairs.

\parag{Depth evaluation setup.} We evaluate depth across single-view (NYUv2~\cite{silberman2012nyuv2}, 7-Scenes, dynamic Bonn~\cite{palazzolo2019bonn}, and TUM-dyn~\cite{sturm2012tum}), two-view (ScanNet-1500 and ScanNet++), and multi-view (ETH3D~\cite{schops2017eth3d}, DTU~\cite{jensen2014dtu}, and Sintel~\cite{butler2012sintel}) benchmarks. Single-view and two-view splits use per-view median scaling, whereas multi-view splits use per-sequence scaling. While SSUP3R runs at $480{\times}640$ without $K$ or test-time optimization, each baseline runs at its native training aspect ratio preserving the central $1{:}1$ square, and E-RayZer~\cite{zhao2026erayzer} uses self-supervised planar Gaussian depth. For fair comparison, we evaluate predictions only within the shared center-square region.

\begin{table*}[!t]
\centering
\caption{\textbf{Dense depth estimation across single-, two-, and multi-view regimes.} \textbf{Bold} marks the best result per column without 3D ground truth or 3D priors; $^\ast$ denotes dynamic scenes, and $^\dagger$ denotes in-domain evaluation on held-out test scenes (all other entries are zero-shot). SSUP3R is trained on a 3-dataset mix (ScanNet, RE10K, and DL3DV).}
\vspace{-0.7em}
\label{tab:depth22}
\small
\setlength{\tabcolsep}{6pt}
\resizebox{\textwidth}{!}{%
\begin{tabular}{lccccccccccc}
\toprule
 & & & \multicolumn{4}{c}{\textbf{1-View Depth (AbsRel$\downarrow$)}} & \multicolumn{2}{c}{\textbf{2-View Depth (AbsRel$\downarrow$)}} & \multicolumn{3}{c}{\textbf{Multi-View Depth (AbsRel$\downarrow$)}} \\
\cmidrule(lr){4-7} \cmidrule(lr){8-9} \cmidrule(lr){10-12}
Method & Zero 3D GT & \multirow{-2}{*}[-0.25ex]{\shortstack{Cam.\ Intrin.\ $K$\\{\scriptsize (train / inference)}}} & NYUv2 & 7-Scenes & Bonn$^\ast$ & TUM-dyn$^\ast$ & SN-1500 & ScanNet++ & ETH3D & DTU & Sintel$^\ast$ \\
\midrule
\multicolumn{12}{l}{\emph{3D-supervised and 3D-pretrained references}} \\
DUSt3R-512~\cite{wang2024dust3r} & \ding{55} & \camkpair{$+K$}{No $K$} & $0.061$ & $0.069$ & $0.136$ & $0.176$ & $0.035$ & $0.037^\dagger$ & $0.042$ & $0.044$ & $0.444$ \\
VGGT~\cite{wang2025vggt} & \ding{55} & \camkpair{$+K$}{No $K$} & $0.048$ & $0.067$ & $0.046$ & $0.110$ & $0.031^\dagger$ & $0.037$ & $0.021$ & $0.009$ & $0.230$ \\
\midrule
\multicolumn{12}{l}{\emph{Appearance-based self-supervised methods}} \\
GasMono~\cite{zhao2023gasmono} (NYUv2) & \ding{51} & \camkpair{$+K$}{No $K$} & $0.104^\dagger$ & $0.125$ & $0.179$ & $0.176$ & --- & --- & --- & --- & $0.536$ \\
Monodepth2~\cite{godard2019monodepth2} (KITTI) & \ding{51} & \camkpair{$+K$}{No $K$} & $0.348$ & $0.441$ & $0.430$ & $0.431$ & --- & --- & --- & --- & $0.654$ \\
Dynamo-Depth~\cite{sun2023dynamodepth} (KITTI) & \ding{51} & \camkpair{$+K$}{No $K$} & $0.320$ & $0.392$ & $0.360$ & $0.425$ & --- & --- & --- & --- & $0.667$ \\
SelfSplat~\cite{kang2025selfsplat} (RE10K) & \ding{51} & \camkpair{$+K$}{$+K$} & --- & --- & --- & --- & $0.164$ & $0.142$ & --- & --- & --- \\
NAS3R~\cite{huang2026nas3r} (RE10K) & \ding{51} & \camkpair{No $K$}{No $K$} & $0.231$ & $0.182$ & $0.279$ & $0.249$ & $0.329$ & $0.214$ & $0.243$ & $0.348$ & $0.603$ \\
E-RayZer~\cite{zhao2026erayzer} (DL3DV) & \ding{51} & \camkpair{No $K$}{No $K$} & $0.273$ & $0.179$ & $0.283$ & $0.247$ & $0.195$ & $0.203$ & $0.147$ & $0.270$ & $0.465$ \\
E-RayZer~\cite{zhao2026erayzer} (7-dataset mix) & \ding{51} & \camkpair{No $K$}{No $K$} & $0.249$ & $0.186$ & $0.300$ & $0.260$ & $0.222$ & $0.207$ & $0.147$ & $0.195$ & $0.492$ \\
\midrule
\multicolumn{12}{l}{\emph{SSUP3R: Closed-loop distillation of self-calibrating bundle adjustment (Ours)}} \\
\textbf{SSUP3R (ViT-H+)} & \ding{51} & \camkpair{No $K$}{No $K$} & $\mathbf{0.090}$ & $\mathbf{0.087}$ & $\mathbf{0.153}$ & $\mathbf{0.126}$ & $\mathbf{0.073}^\dagger$ & $\mathbf{0.105}$ & $\mathbf{0.127}$ & $\mathbf{0.065}$ & $\mathbf{0.458}$ \\
\bottomrule
\end{tabular}}
\vspace{0.3em}
\end{table*}

\begin{table*}[!t]
\centering
\caption{\textbf{Same-training-data depth comparison.} None of the methods rely on 3D ground truth, and all benchmarks are zero-shot. \textbf{Bold} marks the best uncalibrated result per block; $^\ast$ denotes dynamic scenes.}
\vspace{-0.7em}
\label{tab:same_data_depth}
\small
\setlength{\tabcolsep}{10pt}
\resizebox{\textwidth}{!}{%
\begin{tabular}{lccccccccccc}
\toprule
 & & & \multicolumn{4}{c}{\textbf{1-View Depth (AbsRel$\downarrow$)}} & \multicolumn{2}{c}{\textbf{2-View Depth (AbsRel$\downarrow$)}} & \multicolumn{3}{c}{\textbf{Multi-View Depth (AbsRel$\downarrow$)}} \\
\cmidrule(lr){4-7} \cmidrule(lr){8-9} \cmidrule(lr){10-12}
Method & \multirow{-2}{*}[0.3ex]{\shortstack{Training\\Data}} & \multirow{-2}{*}[-0.25ex]{\shortstack{Cam.\ Intrin.\ $K$\\{\scriptsize (train / inference)}}} & NYUv2 & 7-Scenes & Bonn$^\ast$ & TUM-dyn$^\ast$ & SN-1500 & ScanNet++ & ETH3D & DTU & Sintel$^\ast$ \\
\midrule
SelfSplat~\cite{kang2025selfsplat} & \multirow{3}{*}{RE10K} & \camkpair{$+K$}{$+K$} & --- & --- & --- & --- & $0.164$ & $0.142$ & --- & --- & --- \\
NAS3R~\cite{huang2026nas3r} & & \camkpair{No $K$}{No $K$} & $0.231$ & $0.182$ & $0.279$ & $0.249$ & $0.329$ & $0.214$ & $0.243$ & $0.348$ & $0.603$ \\
\textbf{SSUP3R (ViT-L)} & & \camkpair{No $K$}{No $K$} & $\mathbf{0.131}$ & $\mathbf{0.114}$ & $\mathbf{0.224}$ & $\mathbf{0.143}$ & $\mathbf{0.114}$ & $\mathbf{0.139}$ & $\mathbf{0.137}$ & $\mathbf{0.060}$ & $\mathbf{0.518}$ \\
\midrule
SelfSplat~\cite{kang2025selfsplat} & \multirow{3}{*}{DL3DV} & \camkpair{$+K$}{$+K$} & --- & --- & --- & --- & $0.160$ & $0.186$ & --- & --- & --- \\
E-RayZer~\cite{zhao2026erayzer} & & \camkpair{No $K$}{No $K$} & $0.273$ & $0.179$ & $0.283$ & $0.247$ & $0.195$ & $0.203$ & $0.147$ & $0.270$ & $\mathbf{0.465}$ \\
\textbf{SSUP3R (ViT-L)} & & \camkpair{No $K$}{No $K$} & $\mathbf{0.104}$ & $\mathbf{0.101}$ & $\mathbf{0.171}$ & $\mathbf{0.146}$ & $\mathbf{0.125}$ & $\mathbf{0.134}$ & $\mathbf{0.117}$ & $\mathbf{0.067}$ & $0.505$ \\
\bottomrule
\end{tabular}}
\end{table*}

\subsection{Classical Solvers as Self-Supervised Baselines}
\label{sec:exp:classical}
We first remark that uncalibrated training-free classical solvers already outperform published appearance-based self-supervised networks in the ten-view setting, yet prior work often omits them. As shown in~\cref{tab:main_results}, GLOMAP~\cite{pan2024glomap} and RootSIFT~\cite{arandjelovic2012rootsift} with self-calibrating BA reach $70.1$ and $69.9$ RPA@$5^\circ$ on DL3DV, versus $59.9$ for 7-mix E-RayZer~\cite{zhao2026erayzer}. On unseen indoor scenes, RootSIFT with self-calibrating BA widens this lead to $24.1$ versus $7.7$ (12.2 for concurrent Rethinking Asym. \cite{kang2026asymmetry}) for appearance-based baselines on ScanNet++ and $55.7$ versus $38.8$ (resp. 47.7) on 7-Scenes. Even frozen DINOv3-L~\cite{simeoni2025dinov3} with self-calibrating BA exceeds 7-mix E-RayZer across all four ten-view benchmarks, albeit using multi-view optimization rather than feed-forward inference. Incremental COLMAP~\cite{schoenberger2016sfm} lags behind because it drops wide-baseline cameras, which global SfM and self-calibrating BA resolve.

\subsection{Comparison with Baselines}
\label{sec:exp:geometry_vs_appearance}
We compare SSUP3R on camera pose (\cref{tab:main_results,tab:same_data}) and dense depth (\cref{tab:depth22,tab:same_data_depth}) against two families of zero-3D-GT baselines: appearance-based self-supervised methods trained via view synthesis or photometric warping, and uncalibrated classical or feature-based geometric solvers, alongside 3D-supervised models included as references.

\parag{Camera pose estimation.}
As shown in \cref{tab:main_results,fig:pose_qual}, across two-view and ten-view benchmarks, uncalibrated SSUP3R outperforms all baselines that do not rely on 3D ground truth, surpassing every appearance-based self-supervised model as well as classical SfM and DINOv3-based bundle adjustment. Even without post-refinement, our direct feed-forward two-view pose readout remains strong, already exceeding appearance-based baselines on wide-baseline pairs. Providing calibrated intrinsics ($+K$) at test time further boosts accuracy across regimes, matching or even surpassing 3D-supervised reference baselines on several two-view and indoor ten-view splits.

For a fairer, data-matched comparison, we train SSUP3R and the baselines on the same video corpus, RE10K or DL3DV. As shown in \cref{tab:same_data}, with identical training videos, SSUP3R broadly surpasses appearance-based self-supervised baselines, most notably in zero-shot transfer to unseen indoor scenes and multi-view trajectories.

\begin{figure*}[!t]
\centering
\includegraphics[width=\textwidth]{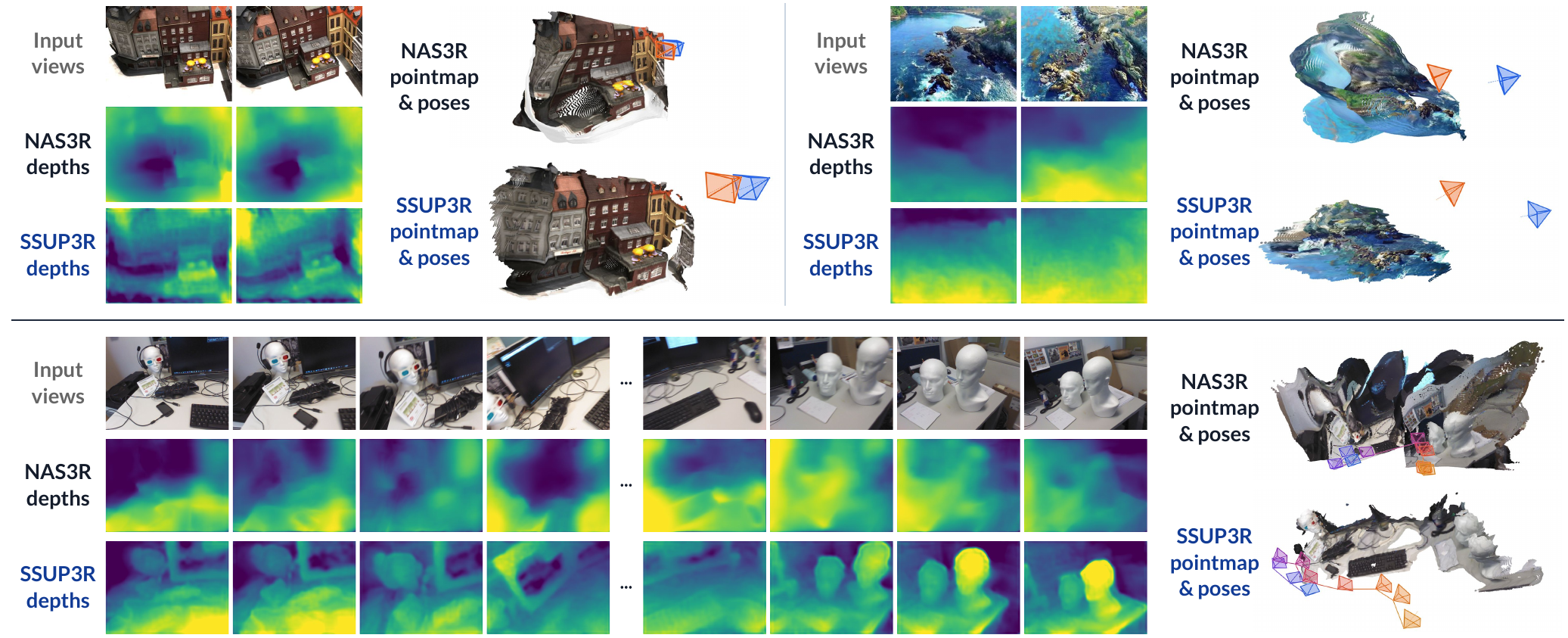}
\vspace{-1.5em}
\caption{\textbf{Zero-shot qualitative comparison without known intrinsics or 3D priors.} \textbf{Top (2-view):}~Given two unposed views from unseen DTU (left) and ACID (right) scenes, NAS3R~\cite{huang2026nas3r} produces over-smoothed depth and warped surfaces, whereas a single feed-forward pass of SSUP3R predicts sharp per-view depth, coherent 3D pointmaps, and accurate camera poses. \textbf{Bottom (10-view):}~Across ten unposed frames from unseen 7-Scenes (eight views shown), SSUP3R reconstructs crisp scene geometry and a globally consistent camera trajectory where NAS3R drifts.}
\label{fig:qualitative}
\vspace{0.5em}
\end{figure*}

\parag{Dense depth estimation.}
Depth inference in SSUP3R requires no test-time optimization. Its direct feed-forward prediction achieves state-of-the-art accuracy among uncalibrated methods trained without 3D ground truth across both in-domain and out-of-domain benchmarks (\cref{tab:depth22}). Although trained solely on static scenes, SSUP3R also predicts accurate depth on dynamic scenes in Bonn, TUM-dyn, and Sintel. Notably, it maintains a wide margin over appearance-based self-supervised baselines, as 2D novel-view synthesis acts only as an indirect geometric proxy, allowing floating primitives on textureless surfaces. In contrast, supervising strictly on certified BA tracks anchors accurate surface geometry that generalizes cleanly across untracked regions. Same-dataset evaluations on RE10K and DL3DV (\cref{tab:same_data_depth}) confirm this trend, with SSUP3R broadly outperforming appearance-based competitors across single-, two-, and multi-view regimes.

\Cref{fig:qualitative} qualitatively compares SSUP3R with NAS3R~\cite{huang2026nas3r} across unseen indoor and outdoor scenes in both two-view and ten-view settings. Without known intrinsics, NAS3R exhibits over-smoothed depth maps, warped surfaces, and multi-view trajectory drift, whereas SSUP3R predicts sharp depth maps, geometrically consistent 3D pointmaps, and accurate camera poses.

%% file: sections/06b_analysis.tex
\begin{figure*}[!t]
\centering
\includegraphics[width=\textwidth,clip]{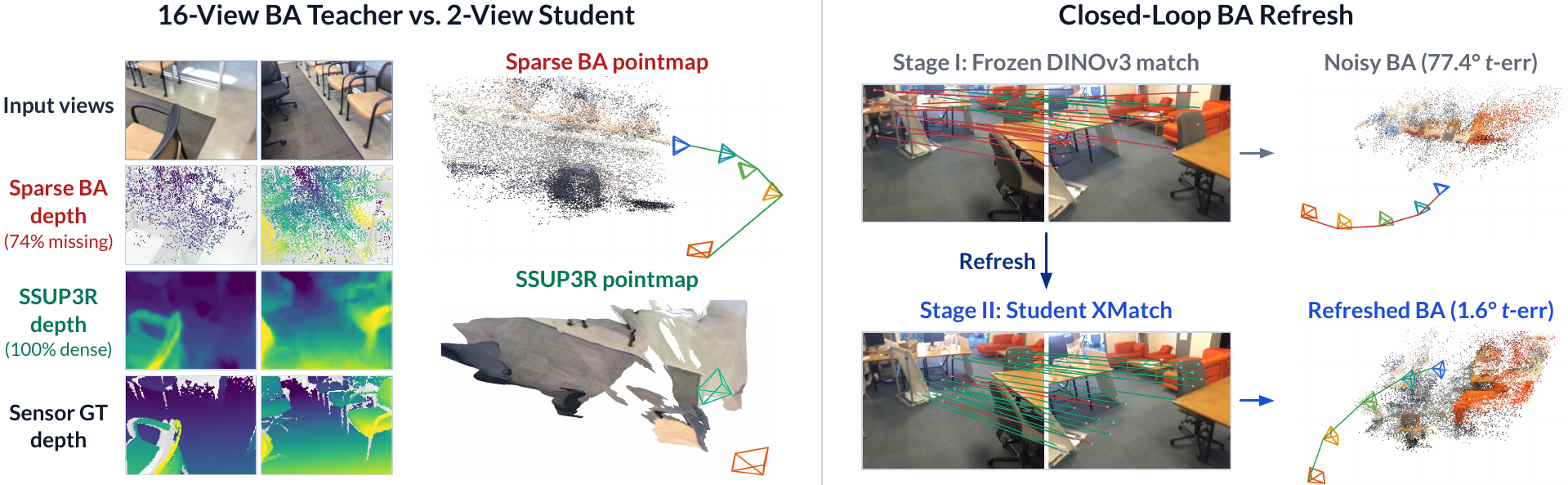}
\vspace{-1.5em}
\caption{\textbf{SSUP3R completes sparse teacher geometry from two views and improves noisy bundle adjustment via closed-loop refresh.} \textbf{Left:}~On ScanNet, 16-view BA triangulates only sparse tracks (leaving $74\%$ of pixels untracked), whereas feed-forward two-view SSUP3R predicts complete dense depth and coherent 3D pointmaps. \textbf{Right:}~On repetitive indoor geometry, frozen DINOv3 matches (Stage~I) suffer from flipped outliers (red) that corrupt initial uncalibrated BA ($77.4^\circ$ $t$-err). Re-solving BA with student \textit{XMatch} correspondences (Stage~II) restores clean inliers (green) and accurate multi-view geometry ($1.6^\circ$ $t$-err).}
\label{fig:mech_visual}
\vspace{-0.3em}
\end{figure*}

\begin{table}[!t]
\centering
\caption{\textbf{Student vs.\ teacher comparison.} Evaluated on held-out 16-frame ScanNet clips under calibrated BA, where 16-view BA triangulates $26\%$ of pixels and interpolates the remaining $74\%$. Pose is evaluated under the default post-refinement setup.}
\vspace{-0.6em}
\label{tab:insights}
\footnotesize
\setlength{\tabcolsep}{2.5pt}
\resizebox{\columnwidth}{!}{%
\begin{tabular}{lccc}
\toprule
 & & \multicolumn{2}{c}{\textbf{Depth (AbsRel$\downarrow$)}} \\
\cmidrule(lr){3-4}
Method & \multirow{-2}{*}[-0.25ex]{\shortstack{\textbf{Pose}\\\textbf{(AUC@$20^\circ\hspace{-0.2pt}\uparrow$)}}} & Tracked ($26\%$) & Untracked ($74\%$) \\
\midrule
16-View DINOv3 + BA & $44.0$ & $0.111$ & $0.207$ \\
2-View SSUP3R (Stage~I) & $44.3$ & $0.073$ & $0.100$ \\
\textbf{2-View SSUP3R (Stage~II)} & $\mathbf{46.6}$ & $\mathbf{0.065}$ & $\mathbf{0.082}$ \\
\bottomrule
\end{tabular}}
\end{table}

\subsection{How the Student Surpasses Its Teacher}
\label{sec:exp:student_vs_teacher}
A natural question arises: \emph{if classical solvers excel on ten overlapping views, why train a neural network?} Across \cref{tab:main_results,tab:depth22,tab:insights} and \cref{fig:analysis,fig:mech_visual,fig:qualitative}, we highlight three capabilities that go beyond the multi-view teacher:

\vspace{-2pt}
\parag{Two-view uncalibrated reconstruction.} Classical bundle adjustment and raw matching break down on the two-view setup. In \cref{tab:main_results}, uncalibrated two-view SSUP3R reaches $60.2$ AUC@$20^\circ$ on ScanNet-1500, versus $13.6$ for RootSIFT+BA and $22.6$ for DINOv3+BA, while surpassing calibrated 3D-supervised SuperGlue ($51.8$) and LoFTR ($57.6$). 

\parag{Complete, accurate dense depth---even from one view.}
Multi-view BA triangulates only sparse tracks ($26\%$ of pixels) and cannot run on a single image, whereas SSUP3R completes the pointmap while preserving object boundaries (\cref{fig:mech_visual}, left). Quantitatively (\cref{tab:insights}), two-view SSUP3R outperforms 16-view BA even at tracked pixels ($0.065$ vs.\ $0.111$ AbsRel) and reduces error by $2.5\times$ across the remaining $74\%$ untracked pixels. 

\emph{Why is initial label noise not an upper bound?} Because a shared DINOv3+DPT network must predict geometry and correspondences as a smooth function of visual appearance across many scenes, its inductive smoothness prior acts as an implicit denoiser. This behavior echoes neural correspondence priors, learning from noisy targets, and weak-to-strong generalization~\cite{attaiki2022ncp,lehtinen2018noise2noise,burns2024weaktostrong}. As a result, the student does not memorize per-clip solver errors. Even on its own training clips, it achieves $43\%$ lower depth error against 3D ground truth than the BA labels it trained on, while producing much smoother correspondences with far fewer gross outliers (see Sup. Mat.).

\parag{Minimal supervision conditions.} We also evaluate how far the teacher's quality can be degraded for the student model to maintain its accuracy (details in Sup. Mat.). We observe that label density, certification, and solver choice are not the main bottlenecks. Sparse ground truth matches dense RGB-D supervision, and keeping just $1\%$ of tracks or switching to COLMAP/RootSIFT preserves accuracy and recovers full density after closing the loop. Even when heavy 3D track outliers or focal-length bias hurt initial accuracy, performance largely recovers after a single BA refresh. Failure occurs only when severe, mutually inconsistent pose and depth errors corrupt nearly all cross-view correspondences, removing the geometric signal needed for both student learning and BA refinement. 

\begin{table}[!t]
\centering
\caption{\textbf{Effect of closed-loop BA refresh.} Uncalibrated ViT-L ($12$k-step) students trained from scratch with vs.\ without refresh. Pose is evaluated under the default post-refinement setup.}
\vspace{-0.6em}
\label{tab:refresh}
\footnotesize
\setlength{\tabcolsep}{3.0pt}
\resizebox{\columnwidth}{!}{%
\begin{tabular}{lccccc}
\toprule
 & \shortstack{\textbf{2-View Pose}\\{\scriptsize (AUC@$20^\circ\uparrow$)}} & \multicolumn{3}{c}{\shortstack{\textbf{10-View Pose}\\{\scriptsize (RPA@$5^\circ\uparrow$)}}} & \shortstack{\textbf{Depth}\\{\scriptsize (AbsRel$\downarrow$)}} \\
\cmidrule(lr){2-2} \cmidrule(lr){3-5} \cmidrule(lr){6-6}
Method & SN-1500 & DL3DV & ScanNet++ & ScanNetv2 & NYUv2 \\
\midrule
Unrefreshed (Stage~I) & $55.2$ & $75.8$ & $27.6$ & $38.4$ & $0.121$ \\
\textbf{Refreshed (Stage~II)} & $\mathbf{57.0}$\,{\tiny\textcolor{green!55!black}{$+1.8$}} & $\mathbf{82.8}$\,{\tiny\textcolor{green!55!black}{$+7.0$}} & $\mathbf{33.4}$\,{\tiny\textcolor{green!55!black}{$+5.8$}} & $\mathbf{42.0}$\,{\tiny\textcolor{green!55!black}{$+3.6$}} & $\mathbf{0.099}$\,{\tiny\textcolor{green!55!black}{$-0.022$}} \\
\bottomrule
\end{tabular}}
\end{table}

\subsection{Closed-Loop Refresh and Scaling}
\label{sec:exp:loop_and_scaling}

\parag{Closed-loop BA refresh.} Closing the loop improves both the teacher pseudo-labels and the Stage~II student. Since the trained student achieves finer sub-pixel matching than frozen DINOv3, re-solving 16-view BA with its correspondences substantially lowers rotation, translation, and depth errors in the generated pseudo-labels, as illustrated in \cref{fig:mech_visual} (right). In \cref{tab:refresh}, both stages are trained from scratch for a fair comparison (rather than continuing from Stage~I). Refreshing the pseudo-labels yields consistent gains across pose and depth, cutting zero-shot NYUv2 depth error by $18.2\%$ ($0.121 \to 0.099$ AbsRel) and improving pose accuracy on every benchmark.

\begin{figure}[!t]
\centering
\includegraphics[width=0.93\columnwidth]{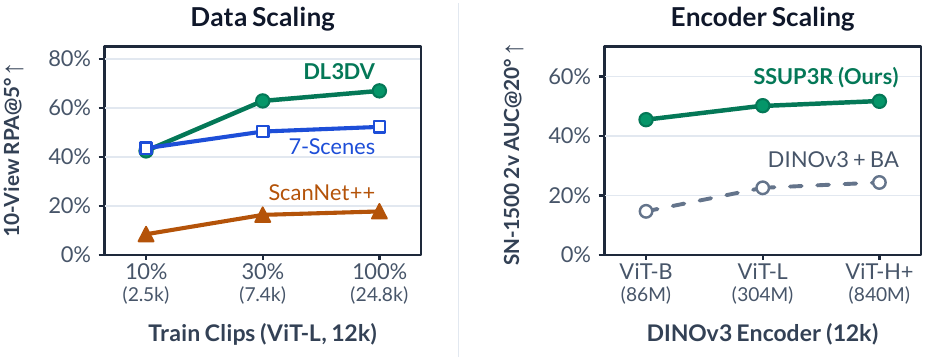}

\vspace{-0.8em}
\caption{\textbf{Data and encoder scaling.} Under a fixed $12$k-step uncalibrated (No-$K$) schedule, SSUP3R scales steadily with unlabeled video volume and backbone capacity. \textbf{Left:}~Increasing ViT-L training clips ($10\% \to 100\%$) boosts ten-view RPA@$5^\circ$ on in-domain DL3DV and unseen 7-Scenes and ScanNet++. \textbf{Right:}~Scaling DINOv3 (ViT-B $\to$ ViT-H+) improves ScanNet-1500 two-view AUC@$20^\circ$, while training-free DINOv3+BA lags far behind.}
\label{fig:analysis}
\vspace{-0.6em}
\end{figure}

\parag{Data and model scaling.} Under a fixed batch size and $12$k-step schedule, SSUP3R scales steadily with both unlabeled video volume and backbone capacity. In \cref{fig:analysis} (left), increasing the ViT-L training pool from $2.5$k to $24.8$k clips ($10\%$ to $100\%$) boosts ten-view RPA@$5^\circ$ on in-domain DL3DV ($42.5 \to 67.0$) as well as unseen 7-Scenes ($43.6 \to 52.3$) and ScanNet++ ($8.5 \to 17.8$). In \cref{fig:analysis} (right), scaling the DINOv3 encoder from ViT-B to ViT-H+ lifts uncalibrated ScanNet-1500 two-view AUC@$20^\circ$ from $45.5$ to $50.9$, whereas training-free DINOv3+BA saturates at a much lower level.

%% file: sections/07_discussion.tex
\section{Conclusion, Limitations, and Future Work}
\label{sec:discussion}

We have presented {SSUP3R}, a 3D reconstruction framework trained without relying on external 3D ground truth, known intrinsics, or 3D-pretrained models. It distills uncalibrated multi-view bundle adjustment from 2D features into a feed-forward two-view pointmap and correspondence network, then closes the loop using the network's refined matches. Our study shows that classical multi-view solvers already match or outperform published rendering-based models trained without 3D ground truth when many views are available, and that distilling geometric solvers provides a far more transferable training signal than appearance losses. Crucially, the resulting feed-forward student surpasses its teacher, running in hundreds of milliseconds from just two uncalibrated views while producing dense depth that is more accurate than 16-view bundle adjustment. More broadly, our analysis demonstrates that initial pseudo-label quality is not an upper bound: a shared two-view student implicitly denoises its sparse pseudo-labels and improves them upon closing the loop. 

Two natural limitations point to future work: (i)~because the student processes image pairs rather than $N$ frames jointly, globally consistent ten-view pose estimation still aggregates pairwise predictions via test-time BA, motivating direct distillation into multi-view feed-forward architectures; (ii)~rigid self-calibrating BA skips pure rotational pans due to focal--scale ambiguity and treats moving objects as outliers, motivating dynamic-object segmentation from BA residuals and streaming reconstruction.

\section*{Acknowledgments}
We thank Leonidas Guibas and Jo\~{a}o Carreira for insightful discussions and valuable feedback throughout this work.

\section*{LLM Usage Statement}
Large language models (Gemini 4 family) were used as general-purpose assistants during the preparation of this work for manuscript editing, figure-layout formatting, and drafting or debugging auxiliary data-processing, evaluation, and plotting scripts. No generative models were used to synthesize experimental data, fabricate quantitative results, or generate visual benchmark outputs. All core scientific ideas, algorithmic designs, mathematical derivations, experimental validations, and final manuscript contents were conceived, verified, and approved by the authors, who take full responsibility for every claim in this paper.

%% file: paper_supp.tex
\appendix
\crefalias{section}{appendix}
\crefalias{subsection}{appendix}
\section*{\Large Appendix}
\addtocontents{toc}{\protect\setcounter{tocdepth}{2}}
\makeatletter
\@starttoc{toc}
\makeatother
\input{sections/supp_A_method}
\input{sections/supp_B_datasets}

\input{sections/supp_C_ablation_study}

\input{sections/supp_G_additional_studies}

\input{sections/supp_D_qualitative}

%% file: sections/supp_A_method.tex
\section{Method Details}
\label{app:method}

We detail the four components of our method (\cref{sec:method}): the uncalibrated multi-view teacher (\cref{app:method:teacher}), the two-view student architecture (\cref{app:method:arch}), the training losses in \cref{eq:total_loss} (\cref{app:method:losses}), and test-time inference (\cref{app:method:inference}).

\subsection{Self-Calibrating Multi-View BA Teacher}
\label{app:method:teacher}
\label{app:details:teacher}

Given an unposed $16$-frame video clip at resolution $H{\times}W = 480{\times}640$, the teacher recovers camera poses, a shared clip focal length $f_{\text{BA}}$, and sparse 3D point tracks using only RGB frames and a frozen 2D DINOv3 encoder~\cite{simeoni2025dinov3}.

\parag{Sub-pixel multi-view tracks.}
To establish dense, sub-pixel correspondences across the $16$-frame clip from DINOv3 features, Stage~I track construction proceeds in three steps:
\begin{itemize}[leftmargin=1.3em,itemsep=1.5pt,topsep=2pt]
    \item \textbf{Feature extraction and multi-stride pairing.} To obtain finer spatial localization than final-layer tokens, we bicubic-upsample each frame by $2\times$ ($960{\times}1280$) and encode it up to intermediate DINOv3 block~$12$, yielding a $60{\times}80$ grid of $\ell_2$-normalized patch descriptors ($8$\,px effective stride at input resolution). To span both short-range motion and wide-baseline views, we form frame pairs across temporal strides $\{1, 2, 3, 4, 6, 8, 10, 12, 15\}$.
    \item \textbf{Sub-pixel pairwise matching.} On each frame pair, we compute dual-softmax matching probabilities~\cite{sun2021loftr} over the cosine-similarity matrix at temperature $0.10$, retaining mutual nearest neighbors with raw cosine similarity $> 0.35$. Because patch centers lie on a coarse $8$\,px grid, we refine each match to sub-pixel coordinates via a local $3{\times}3$ soft-argmax (temperature $0.02$) and keep only matches with forward--backward cycle error $\le 4.5$\,px.
    \item \textbf{Multi-view track merging and propagation.} We merge cycle-consistent pairwise matches across frames into multi-view tracks~\cite{schoenberger2016sfm}, propagate them into unmatched views using bidirectional $2{\times}2$ local affine Jacobians fitted from neighboring matches, and retain up to $16{,}384$ initial tracks per clip ranked by length and confidence.
\end{itemize}
In Stage~II (\cref{sec:method:loop}), we replace frozen DINOv3 matching with the Stage~I student's \textit{XMatch} correspondences, while keeping track merging and all subsequent steps unchanged.

\parag{Self-calibration and registration.}
To initialize the camera intrinsics, we model centered pinhole cameras with principal point $(W/2, H/2)$, zero lens distortion, and a shared clip focal length $f_{\text{BA}}$. We estimate fundamental matrices across well-supported frame pairs using RANSAC~\cite{fischler1981ransac} and recover $f_{\text{BA}}$ by enforcing equal singular values on the induced essential matrices~\cite{mendonca1999selfcal}, defaulting to $0.88\max(H, W)$ when epipolar support is weak.

To register camera poses across the clip, we reconstruct a high-parallax seed pair with the five-point algorithm~\cite{nister2004fivepoint} to triangulate initial 3D tracks and register the remaining frames incrementally via PnP~\cite{ke2017ap3p} (falling back to pairwise pose and scale chaining if PnP has too few inliers).

\parag{Bundle adjustment and epipolar densification.}
To jointly refine all registered camera poses, the shared log focal length $\log f_{\text{BA}}$, and the 3D track points, we run Levenberg--Marquardt bundle adjustment~\cite{hartley2004multiple} under a confidence-weighted Cauchy reprojection loss with a weak prior toward the initial focal estimate. To stabilize the optimization against focal--depth ambiguity, we further apply Schur-complement orthogonalization~\cite{triggs1997autocalibration,hartley2004multiple}, decoupling updates to $\log f_{\text{BA}}$ from camera translations.

Finally, to expand scene coverage beyond sparse tracks, we search along multi-view epipolar segments at uncovered pixels using per-clip PCA features and local RGB correlation, retaining points consistent across at least three views before running a brief pose refinement.

\parag{Camera and pair certification.}
To prevent degenerate reconstructions from corrupting student training, we certify cameras and frame pairs against geometric quality criteria before generating training targets.

Specifically, a camera is certified if it is registered with sufficient post-BA inlier tracks ($\ge 12$) and a low median reprojection error ($\le 1.8$\,px). A frame pair $(A, B)$ is certified if both cameras are certified, each view has adequate projected track coverage ($\ge 16$ pixels), and the pair exhibits non-trivial ray parallax ($\ge 2.0^\circ$). Uncertified pairs contribute zero training gradient.

\subsection{Two-View Student Architecture}
\label{app:method:arch}

To reconstruct 3D geometry from two uncalibrated images $(I_A, I_B)$ at resolution $H{\times}W = 480{\times}640$ in a single feed-forward pass, the student builds on the 2D self-supervised DINOv3 ViT~\cite{simeoni2025dinov3}, keeping the backbone frozen except for zero-initialized rank-$16$ LoRA adapters on its last $6$ blocks. Across the encoder depth, we extract stride-$16$ patch tokens from $5$ evenly spaced blocks (including the final block) and fuse them via a linear projection. We then prepend learnable camera tokens for each view and process both streams through an $8$-block transformer with alternating intra-frame self-attention, cross-view attention, and MLP layers. Evaluating the network symmetrically on $(I_A, I_B)$ and $(I_B, I_A)$ drives three types of prediction heads:

\parag{Camera pose and focal length.}
To recover camera pose and intrinsics without known calibration, an MLP head (\textit{Pose Head}) applied to the decoded camera tokens predicts relative pose and focal lengths through two branches.

First, the pose branch predicts the relative similarity transform $(R_{AB}, t_{AB}, s_{AB}) \in \Sim(3)$ mapping camera-$B$ coordinates into camera-$A$ coordinates, where $R_{AB} \in \SO(3)$ is the rotation, $t_{AB} \in \R^3$ is the translation vector, and $s_{AB} > 0$ is the scale factor (with $(R_{BA}, t_{BA}, s_{BA})$ predicted on the reverse pass).

Second, following~\cite{wang2025vggt,jiang2025rayzer}, the focal branch outputs a scalar logit $z_V \in \R$ for each view $V \in \{A, B\}$ and maps it to a bounded positive focal length around a nominal prior $f_0$:
\begin{equation}
\hat f_V = f_0 \exp\!\bigl(\beta\tanh(z_V)\bigr), \quad V \in \{A, B\},
\label{eq:focal_param}
\end{equation}
where $f_0 = 0.90\,W$ ($\approx 58^\circ$ horizontal FoV for image width $W$) and $\beta = 0.95$ bounds $\hat f_V$ to physically plausible horizontal fields of view ($\approx 24^\circ$--$110^\circ$). Combined with the centered principal point $(W/2, H/2)$, $\hat f_V$ defines the predicted pinhole intrinsic matrix $\hat K_V \in \R^{3 \times 3}$.

\parag{Dense 3D pointmaps.}
To predict complete scene surfaces in a shared coordinate frame, two RGB-guided DPT heads~\cite{wang2024dust3r} (\textit{Depth Head} and \textit{Cross-Depth Head}) upsample the $30{\times}40$ decoded tokens to stride~$4$ ($120{\times}160$), regressing positive ray distances $d_A^A(u), d_B^A(v) > 0$ and confidences $C_A^A(u), C_B^A(v) > 1$ for pixels $u$ in view~$A$ and $v$ in view~$B$. Combining these ray distances with the predicted pose and intrinsics constructs the own-frame and cross-frame 3D pointmaps $X_A^A(u), X_B^A(v) \in \R^3$ in camera-$A$ coordinates:
\begin{equation}
\begin{aligned}
X_A^A(u) &= d_A^A(u)\,\tilde r_A(u), \\
X_B^A(v) &= s_{AB} R_{AB}\bigl(d_B^A(v)\,\tilde r_B(v)\bigr) + t_{AB},
\end{aligned}
\label{eq:student_pointmaps}
\end{equation}
where $\tilde r_V(q) \in \R^3$ denotes the unit viewing ray of pixel $q = (q_x, q_y)$ in view $V \in \{A, B\}$ under the predicted intrinsics $\hat K_V$:
\begin{equation}
\tilde r_V(q) = \frac{\hat K_V^{-1}[q_x, q_y, 1]^\top}{\bigl\|\hat K_V^{-1}[q_x, q_y, 1]^\top\bigr\|_2}.
\label{eq:unit_ray}
\end{equation}
Parameterizing $(X_A^A, X_B^A)$ through $\tilde r_A$, $\tilde r_B$, and $(R_{AB}, t_{AB}, s_{AB})$ allows the 3D pointmap loss to backpropagate gradients jointly into the depth, cross-depth, and pose heads.

\parag{Feature-anchored cross-matcher (\textit{XMatch}).}
To establish wide-baseline correspondences without drifting from 2D visual priors during closed-loop training, the \textit{XMatch Head} (\cref{fig:pipeline}) operates in two stages:
\begin{itemize}[leftmargin=1.3em,itemsep=2pt,topsep=2pt]
    \item \textbf{Feature anchoring:} At each patch, a zero-initialized head predicts a $\tanh$-bounded residual $\Delta \in \R^D$ from the cross-attended decoder token and adds it to the unit-norm frozen DINOv3 feature $\mathbf{f}^{\text{DINO}} \in \R^D$:
    \begin{equation}
    \hat{\mathbf{f}} = \frac{\mathbf{f}^{\text{DINO}} + \Delta}{\bigl\|\mathbf{f}^{\text{DINO}} + \Delta\bigr\|_2}.
    \label{eq:xmatch_cone}
    \end{equation}
    At initialization ($\Delta = \mathbf{0}$), $\hat{\mathbf{f}} = \mathbf{f}^{\text{DINO}}$, while enforcing $\|\Delta\|_2 < 0.5$ keeps $\hat{\mathbf{f}}$ within a $30^\circ$ angular cone around $\mathbf{f}^{\text{DINO}}$ throughout training.
    \item \textbf{Coarse-to-fine matching:} Following~\cite{sun2021loftr}, we first match the anchored feature maps $(\hat{\mathbf{f}}_A, \hat{\mathbf{f}}_B)$ via dual-softmax and a local $3{\times}3$ soft-argmax to obtain coarse pixel matches $(u_A, u_B^c)$. A lightweight convolutional head then inspects a $9{\times}9$ window around $u_B^c$ to predict a sub-pixel offset $\delta_B \in \R^2$ and a confidence gate $g \in (0, 1)$, refining the match to $u_B = u_B^c + g\,\delta_B$.
\end{itemize}

\subsection{Student Training Losses}
\label{app:method:losses}

On certified training pairs, we minimize \cref{eq:total_loss} with unit weights ($\lambda_{\text{pm}} = \lambda_{\text{pose}} = \lambda_{\text{track}} = \lambda_{\text{focal}} = 1$) and no photometric or smoothness regularizers. Throughout, $\mathcal{H}_\delta(r)$ denotes the smooth Huber loss, equal to $r^2 / (2\delta)$ for $|r| \le \delta$ and $|r| - \delta/2$ otherwise.

\parag{Pointmap loss ($\mathcal{L}_{\text{pm}}$).}
To distill dense 3D geometry from sparse, scale-ambiguous teacher tracks, we follow DUSt3R~\cite{wang2024dust3r} and evaluate a confidence-weighted regression loss over the tracked pixel sets $\Omega_A, \Omega_B$. For each view $V \in \{A, B\}$, let $X_V^A(u)$ and $C_V^A(u) > 1$ denote the student's predicted 3D pointmap and per-pixel confidence in camera-$A$ coordinates, $\hat X_V^A(u)$ the corresponding teacher triangulated pointmap, and $z, \hat z$ their respective mean Euclidean distances from the origin across all tracked pixels in both views:
\begin{equation}
\begin{aligned}
&\mathcal{L}_{\text{pm}} = \frac{1}{2}\sum_{V \in \{A, B\}} \frac{1}{|\Omega_V|}\sum_{u \in \Omega_V} \\[-2pt]
&\quad \left( C_V^A(u)\left\|\frac{X_V^A(u)}{z} - \frac{\hat X_V^A(u)}{\hat z}\right\|_2 - \alpha \log C_V^A(u) \right),
\end{aligned}
\label{eq:loss_pm}
\end{equation}
where $\alpha = 0.2$ regularizes confidence. The loss is averaged symmetrically over $(I_A, I_B)$ and $(I_B, I_A)$, and untracked pixels incur zero loss.

\parag{Pose and scale loss ($\mathcal{L}_{\text{pose}}$).}
To distill relative rotation, translation, and scale jointly, we compare the student's predicted $(R_{AB}, t_{AB}, s_{AB})$ against the teacher's relative transform $(\hat R_{AB}, \hat t_{AB}, \hat s_{AB})$ normalized by mean clip depth:
\begin{equation}
\begin{aligned}
\mathcal{L}_{\text{pose}} &= \bigl\|R_{AB} - \hat R_{AB}\bigr\|_F^2 + \left\|\frac{t_{AB}}{\|t_{AB}\|_2} - \frac{\hat t_{AB}}{\|\hat t_{AB}\|_2}\right\|_2^2 \\
&\quad + \mathcal{H}_\delta\!\bigl(\|t_{AB} - \hat t_{AB}\|_2\bigr) + \bigl(\log s_{AB} - \log \hat s_{AB}\bigr)^2,
\end{aligned}
\label{eq:loss_pose}
\end{equation}
where $\|\cdot\|_F$ is the Frobenius norm and $\mathcal{H}_\delta(r)$ denotes the Huber loss ($\delta = 0.10$). As above, $\mathcal{L}_{\text{pose}}$ is averaged symmetrically over $(I_A, I_B)$ and $(I_B, I_A)$.

\parag{Track correspondence loss ($\mathcal{L}_{\text{track}}$).}
To distill both patch-level and sub-pixel matching in \textit{XMatch}, we optimize $\mathcal{L}_{\text{track}} = \mathcal{L}_{\text{coarse}} + \mathcal{L}_{\text{fine}}$. Following~\cite{sun2021loftr}, we define $\mathcal{L}_{\text{coarse}}$ as the bidirectional negative log-likelihood over the set $\mathcal{M}$ of co-visible teacher patch pairs $(p, q)$:
\begin{equation}
\begin{aligned}
\mathcal{L}_{\text{coarse}} = -\frac{1}{2|\mathcal{M}|}\sum_{(p, q) \in \mathcal{M}} \Bigl(&\log P_{A\to B}(p, q) \\[-2pt]
&+ \log P_{B\to A}(p, q)\Bigr),
\end{aligned}
\label{eq:loss_coarse}
\end{equation}
where $P_{A\to B}(p, q)$ and $P_{B\to A}(p, q)$ are the row-wise ($A\!\to\!B$) and column-wise ($B\!\to\!A$) softmax matching probabilities of the scaled cosine similarities $\langle \hat{\mathbf{f}}_A(p), \hat{\mathbf{f}}_B(q)\rangle / \tau$ with temperature $\tau = 0.12$.

For sub-pixel refinement, let $\mathcal{M}'$ denote the subset of co-visible tracks whose coarse match $u_B^c$ lies within $15$\,px of the teacher's continuous 2D target $\hat u_B \in \R^2$. Applying the coordinate-wise Huber loss $\mathcal{H}_{\delta_{\text{fine}}}$ ($\delta_{\text{fine}} = 3.5$\,px), we minimize
\begin{equation}
\mathcal{L}_{\text{fine}} = \frac{1}{|\mathcal{M}'|}\sum_{(u_B, \hat u_B) \in \mathcal{M}'} \mathcal{H}_{\delta_{\text{fine}}}\!\bigl(u_B - \hat u_B\bigr),
\label{eq:loss_fine}
\end{equation}
averaged symmetrically over $(I_A, I_B)$ and $(I_B, I_A)$.

\parag{Focal loss ($\mathcal{L}_{\text{focal}}$).}
To align the predicted focal lengths $\hat f_V$ with the teacher's clip focal length $f_{\text{BA}}$, we penalize their log-space deviation using the Huber loss $\mathcal{H}_\delta$ ($\delta = 0.10$):
\begin{equation}
\mathcal{L}_{\text{focal}} = \frac{1}{2}\sum_{V \in \{A, B\}} \mathcal{H}_\delta\!\bigl(\log(\hat f_V / f_{\text{BA}})\bigr).
\label{eq:loss_focal}
\end{equation}

\subsection{Inference}
\label{app:method:inference}

\parag{Feed-forward single-, two-, and multi-view depth.}
Depth estimation requires zero test-time optimization. For \textit{two-view} depth on a pair $(I_A, I_B)$, view~$A$'s planar depth is read directly from the own-frame pointmap as $D_A(u) = [X_A^A(u)]_z$ and bilinearly upsampled to image resolution. For \textit{single-view} depth, an image $I$ is passed as a duplicated pair $(I, I)$. For \textit{multi-view} depth of a target frame $I_t$ given context frames $\{I_m\}_{m=1}^M$, we run pairwise passes $\{(I_t, I_m)\}_{m=1}^M$ to obtain depth-confidence pairs $\{(D_{t,m}, C_{t,m})\}_{m=1}^M$, align each prediction to $D_{t,1}$ by the median ratio $s_m = \operatorname{med}(D_{t,1}) / \operatorname{med}(D_{t,m})$, and fuse them via confidence-weighted star-graph averaging:
\begin{equation}
D_t^{\text{fused}}(u) = \frac{\sum_{m=1}^M C_{t,m}(u)\, s_m D_{t,m}(u)}{\sum_{m=1}^M C_{t,m}(u)}.
\label{eq:star_fusion}
\end{equation}

\parag{Two-view pose readouts.}
Given $(I_A, I_B)$, relative pose is obtained in one of two modes:
\begin{itemize}[leftmargin=1.3em,itemsep=1.5pt,topsep=2pt]
    \item \textbf{Solver-free (\textit{Pose Head}):} We symmetrize the direct \textit{Pose Head} predictions $T_{AB}$ and $T_{BA}^{-1}$ in closed form with zero RANSAC iterations.
    \item \textbf{Geometric post-refinement (default):} Following correspondence- and pointmap-based pose estimation~\cite{sarlin2020superglue,wang2024dust3r,leroy2024mast3r}, we recover relative pose in 2D pixel space from the sub-pixel \textit{XMatch} matches and own-frame pointmaps $(X_A^A, X_B^B)$. Specifically, we select the focal length with the strongest epipolar support across the \textit{Pose Head} prediction and a small canonical grid, evaluate candidate poses via five-point RANSAC~\cite{nister2004fivepoint,fischler1981ransac} and PnP~\cite{ke2017ap3p} with Levenberg--Marquardt refinement~\cite{hartley2004multiple}, and fall back to the \textit{Pose Head} on degenerate pairs.
\end{itemize}

\parag{Multi-view pose readouts.}
Given a multi-view set (\eg, $10$ views forming $\binom{10}{2} = 45$ pairs), pairwise predictions are combined in two corresponding modes:
\begin{itemize}[leftmargin=1.3em,itemsep=1.5pt,topsep=2pt]
    \item \textbf{Solver-free pose synchronization:} Following~\cite{dong2025reloc3r}, we aggregate all pairwise \textit{Pose Head} predictions into global camera poses via $\SO(3)$ SVD rotation averaging~\cite{hartley2013rotation} and weighted graph-Laplacian least-squares translation synchronization~\cite{ozyesil2015robust}.
    \item \textbf{Self-calibrating bundle adjustment (default):} We run the self-calibrating bundle adjustment of \cref{app:method:teacher} over the sub-pixel \textit{XMatch} correspondences from all pairs, falling back to two-view geometric post-refinement.
\end{itemize}

\parag{Optional calibrated ($+K$) mode.}
Although SSUP3R is trained without calibration, known test-time intrinsics $K$ can be supplied in both two-view and multi-view modes without retraining. Specifically, $K$ directly replaces focal selection in two-view five-point/PnP refinement and remains fixed during multi-view bundle adjustment.

\parag{Inference latency.}
For the ViT-H+ model on a single NVIDIA B200 GPU ($480{\times}640$, batch size $1$), feed-forward single-view depth takes $18.2$\,ms and two-view solver-free inference takes $22.8$\,ms ($1.04$\,s for $10$-view pose synchronization). Enabling geometric post-refinement increases two-view latency to $185.6$\,ms ($16.1$\,s for $10$-view self-calibrating BA).

%% file: sections/supp_B_datasets.tex
\section{Datasets and Metrics}
\label{app:datasets}

In this section, we detail our training datasets (\cref{app:datasets:train}), the pose and depth evaluation benchmarks (\cref{app:datasets:eval}), and the formal definitions of all metrics (\cref{app:datasets:metrics}).

\subsection{Training Datasets}
\label{app:datasets:train}
\label{app:details:hygiene}

Our training setup draws $16$-frame $480{\times}640$ clips with a $1{:}1{:}1$ sampling ratio across three unlabeled video datasets.

\parag{ScanNet~\cite{dai2017scannet}.}
We extract handheld indoor clips by sampling uniform stride-$6$ RGB sequences from raw room scans, skipping stationary or lost-tracking segments.

\parag{RealEstate10K (RE10K)~\cite{zhou2018stereo}.}
We extract indoor and outdoor real-estate walkthrough clips directly from raw videos without reading camera metadata. Specifically, we measure frame-to-frame pixel differences on downsampled $48{\times}64$ grayscale frames to reject static segments and shot cuts, and sample $16$ frames spaced evenly in cumulative pixel change while keeping training scenes strictly disjoint from the RE10K evaluation split.

\parag{DL3DV-10K~\cite{ling2024dl3dv}.}
We extract diverse indoor and outdoor clips using the same pixel-difference sampling, excluding all $140$ official DL3DV test scene hashes. Following \citet{kang2026asymmetry}, each $16$-frame clip is sampled from a tight $36$--$96$-frame segment ($55\%$ at $36$--$54$ frames, $45\%$ at $68$--$96$ frames).

\subsection{Evaluation Benchmarks}
\label{app:datasets:eval}

We specify the splits, domains, and protocols for all main-paper benchmarks (\cref{tab:main_results,tab:same_data,tab:depth22,tab:same_data_depth}).

\parag{Camera pose benchmarks.}
We follow standard public test splits and frame-sampling protocols across two setups:
\begin{itemize}[leftmargin=1.3em,itemsep=1.5pt,topsep=2pt]
    \item \textbf{Two-view:} Following~\cite{ye2025noposplat,huang2025spfsplatv2}, we use fixed test-pair indices on RE10K~\cite{zhou2018stereo} ($5{,}601$ pairs) and zero-shot ACID~\cite{liu2021infinitenature} ($1{,}341$ pairs), and evaluate the official SuperGlue~\cite{sarlin2020superglue} wide-baseline indoor split on ScanNet-1500~\cite{dai2017scannet} ($1{,}500$ pairs).
    \item \textbf{Ten-view:} Following E-RayZer~\cite{zhao2026erayzer}, we sample $10$ evenly spaced frames per scene (evaluating all $\binom{10}{2} = 45$ pairs) on DL3DV~\cite{ling2024dl3dv} ($140$ scenes, $96$-frame span), zero-shot ScanNet++~\cite{yeshwanth2023scannetpp} ($92$ scenes, $48$-frame $6$-fps span), and zero-shot 7-Scenes~\cite{shotton2013scenes} ($18$ official test sequences, $256$-frame span). On ScanNetv2~\cite{dai2017scannet} ($97$ scenes), we follow~\cite{kang2026asymmetry} and sample $10$ evenly spaced frames over a $192$-frame span. For a fair pairwise comparison in \cref{tab:main_results}, ten-view DUSt3R-512 uses the same self-calibrating BA solver (which outperforms its native \texttt{cloud\_opt} alignment across all splits).
\end{itemize}

\parag{Dense depth benchmarks.}
We evaluate feed-forward depth across three setups using standard public splits and sampling protocols:
\begin{itemize}[leftmargin=1.3em,itemsep=1.5pt,topsep=2pt]
    \item \textbf{Single-view:} Zero-shot evaluation on NYUv2~\cite{silberman2012nyuv2} (test split, $654$ frames), 7-Scenes~\cite{shotton2013scenes} ($18$ test sequences at stride~$10$, $1{,}700$ frames), Bonn~\cite{palazzolo2019bonn} ($5$ dynamic sequences, frames $30$--$139$ each, $550$ frames), and TUM-dyn~\cite{sturm2012tum} ($2$ dynamic walking sequences, $1{,}544$ frames).
    \item \textbf{Two-view:} ScanNet-1500~\cite{dai2017scannet} (the same $1{,}500$ SuperGlue~\cite{sarlin2020superglue} pairs) and zero-shot ScanNet++~\cite{yeshwanth2023scannetpp} (consecutive pairs from the $10$ E-RayZer~\cite{zhao2026erayzer} views across $92$ scenes, $828$ pairs).
    \item \textbf{Multi-view and video:} Zero-shot evaluation under the RobustMVD protocol ($11$ views) on ETH3D~\cite{schops2017eth3d} ($104$ indoor/outdoor views) and DTU~\cite{jensen2014dtu} ($110$ tabletop views), alongside dynamic video depth on Sintel~\cite{butler2012sintel} (all $23$ training sequences, \textit{final} pass, $1{,}064$ frames).
\end{itemize}

\subsection{Evaluation Metrics}
\label{app:datasets:metrics}
\label{app:details:protocols}

\parag{Camera pose metrics.}
For a predicted relative pose $(R, t)$ and ground truth $(R^*, t^*)$, we compute the geodesic rotation error and angular translation-direction error (in degrees):
\begin{equation}
\begin{aligned}
\text{R-err} &= \arccos\!\left(\frac{\tr(R^\top R^*) - 1}{2}\right), \\
\text{t-err} &= \arccos\!\left(\frac{\langle t, t^*\rangle}{\|t\|_2\,\|t^*\|_2}\right).
\end{aligned}
\label{eq:pose_errors}
\end{equation}
Following standard conventions, all $2$-view and $10$-view benchmarks treat $t$ and $-t$ as equivalent by replacing $\text{t-err}$ with $\min(\text{t-err}, 180^\circ - \text{t-err}) \in [0^\circ, 90^\circ]$~\cite{ye2025noposplat,zhao2026erayzer}, except ScanNet-1500, which preserves translation sign ($\text{t-err} \in [0^\circ, 180^\circ]$)~\cite{sarlin2020superglue}.

We score all $N$ pairs without filtering, assigning $180^\circ$ error to any pair with an unregistered camera. With combined pair error $e_i = \max(\text{R-err}_i, \text{t-err}_i)$, we report Relative Pose Accuracy ($\text{RPA}@\tau$, $\tau = 5^\circ$ on $10$-view splits) and Area Under the Curve ($\text{AUC}@\tau$, $\tau = 20^\circ$ on $2$-view splits):
\begin{equation}
\begin{aligned}
\text{RPA}@\tau &= \frac{100}{N}\sum_{i=1}^{N}\mathbb{I}(e_i \le \tau), \\
\text{AUC}@\tau &= \frac{1}{\tau}\int_{0}^{\tau} \text{RPA}@\theta\,\dd\theta.
\end{aligned}
\label{eq:pose_metrics}
\end{equation}

\parag{Dense depth metrics.}
Each predicted depth map $d$ is bilinearly resized to the resolution of the ground-truth depth $d^*$ and evaluated over valid pixels $\mathcal{V}$ within the shared central square (\cref{sec:exp:setup}), subject to each benchmark's standard depth bounds. To account for scale ambiguity without shift, we fit a single positive scale factor $s > 0$ over $\mathcal{V}$. Single-view and two-view benchmarks adopt standard per-view median scaling~\cite{zhou2017sfmlearner,wang2024dust3r}, whereas multi-view benchmarks adopt per-sequence scale alignment~\cite{wang2024dust3r,wang2025cut3r}. Given the scale-aligned prediction $s\,d$, we report Absolute Relative Error:
\begin{equation}
\text{AbsRel} = \frac{1}{|\mathcal{V}|}\sum_{u \in \mathcal{V}} \frac{\bigl|s\,d(u) - d^*(u)\bigr|}{d^*(u)}.
\label{eq:absrel_metric}
\end{equation}

\parag{Focal-length metric.}
For uncalibrated focal-length evaluation, we measure the per-camera relative error between predicted focal length $f$ and ground truth $f^*$:
\begin{equation}
e_f = \frac{|f - f^*|}{f^*} \times 100\%.
\label{eq:focal_error}
\end{equation}

%% file: sections/supp_C_ablation_study.tex
\begin{table*}[!t]
\centering
\caption{\textbf{Teacher multi-view clip length and epipolar densification.} All runs train for $6$k steps (ViT-L, Stage~I, No $K$) on ScanNet. ``Densif.'' denotes the epipolar densification, and $^\dagger$ denotes in-domain test scenes.}
\vspace{-0.7em}
\label{tab:ablation_teacher}
\small
\setlength{\tabcolsep}{6pt}
\resizebox{\textwidth}{!}{%
\begin{tabular}{ccccccccccc}
\toprule
 & & \multicolumn{2}{c}{\textbf{Teacher Track}} & \multicolumn{2}{c}{\textbf{2-View Pose (AUC@$20^\circ\uparrow$)}} & \multicolumn{4}{c}{\textbf{10-View Relative Pose (RPA@$5^\circ\uparrow$)}} & \textbf{Depth (AbsRel$\downarrow$)} \\
\cmidrule(lr){3-4} \cmidrule(lr){5-6} \cmidrule(lr){7-10} \cmidrule(lr){11-11}
Frames & Densif. & Tracks/Clip$\uparrow$ & Tracked Px$\uparrow$ & RE10K & ScanNet-1500 & DL3DV & ScanNet++ & 7-Scenes & ScanNetv2 & NYUv2 \\
\midrule
$4$ & \ding{51} & $\phantom{0}4{,}967$ & $18.9\%$ & $58.1$ & $43.5^\dagger$ & $71.4$ & $29.7$ & $55.1$ & $38.7^\dagger$ & $0.175$ \\
$8$ & \ding{51} & $12{,}006$ & $\mathbf{28.4\%}$ & $63.4$ & $50.8^\dagger$ & $74.9$ & $\mathbf{31.5}$ & $\mathbf{58.5}$ & $39.8^\dagger$ & $0.131$ \\
$16$ & \ding{55} & $\phantom{0}3{,}234$ & $\phantom{0}5.9\%$ & $\mathbf{65.1}$ & $50.7^\dagger$ & $66.0$ & $22.9$ & $56.2$ & $35.4^\dagger$ & $\mathbf{0.110}$ \\
\midrule
$\mathbf{16}$ & \ding{51} & $\mathbf{21{,}206}$ & $27.8\%$ & $64.3$ & $\mathbf{51.3}^\dagger$ & $\mathbf{75.4}$ & $29.5$ & $57.7$ & $\mathbf{40.4}^\dagger$ & $0.126$ \\
\bottomrule
\end{tabular}}
\vspace{-0.5em}
\end{table*}

\section{Additional Ablation Study}
\label{app:ablation_study}
In this section, we present controlled ablations covering the multi-view teacher (\cref{app:ablation:teacher}), and student backbone adaptation (\cref{app:ablation:student}).

\subsection{Teacher Design}
\label{app:ablation:teacher}

\parag{Teacher clip length.}
As shown in \cref{tab:ablation_teacher}, restricting the teacher to $4$-frame clips limits baseline parallax and degrades both dense depth and camera pose. Increasing to $8$ frames largely matches the $16$-frame setting on multi-view pose across benchmarks, whereas $16$ frames yield denser tracks per clip and lower depth error from stronger bundle adjustment constraints.

\parag{Epipolar densification.}
\Cref{tab:ablation_teacher} also shows that post-BA epipolar densification substantially increases track count and pixel coverage, which consistently strengthens ten-view pose across all benchmarks. Although densification slightly degrades Stage~I depth due to epipolar matching noise, we retain it for multi-view matching and rely on the Stage~II closed-loop refresh to refine depth once learned correspondences replace the initial matches.

\begin{table}[!t]
\centering
\caption{\textbf{Comparison of multi-view teachers.} Camera and pair certification rates, tracked pixel coverage, and pose accuracy evaluated on $512$ ScanNet clips across all pairs (including uncertified pairs).}
\vspace{-0.6em}
\label{tab:ablation_teacher_frontend}
\footnotesize
\setlength{\tabcolsep}{5pt}
\resizebox{\columnwidth}{!}{%
\begin{tabular}{llcccc}
\toprule
Frontend & Solver & \shortstack{Cert.\\Cams$\uparrow$} & \shortstack{Cert.\\Pairs$\uparrow$} & \shortstack{Tracked\\Pixels$\uparrow$} & \shortstack{Pose\\AUC@$20^\circ\uparrow$} \\
\midrule
COLMAP 4.0.4 & Inc.\ SfM & $71.5\%$ & $52.9\%$ & $\phantom{0}1.5\%$ & $35.3$ \\
RootSIFT & Self-Cal BA & $90.2\%$ & $72.2\%$ & $13.6\%$ & $41.2$ \\
\midrule
\textbf{DINOv3} & Self-Cal BA & $\mathbf{99.95\%}$ & $\mathbf{85.7\%}$ & $\mathbf{28.6\%}$ & $\mathbf{42.2}$ \\
\bottomrule
\end{tabular}}
\vspace{-0.5em}
\end{table}

\parag{Choice of multi-view teacher.}
Training an uncalibrated two-view student requires teacher pseudo-labels that remain dense and reliable across wide baselines. In \cref{tab:ablation_teacher_frontend}, handcrafted keypoint pipelines fail to register a large share of textureless indoor frames and produce sparse tracks. By contrast, dense DINOv3 matching certifies nearly every camera with substantially higher coverage and the highest pose accuracy.

\subsection{Student Design}
\label{app:ablation:student}

\begin{table*}[!t]
\centering
\caption{\textbf{LoRA adaptation on DINOv3.} Both runs train for 6k steps on the three-dataset mix (ViT-L, Stage~I, no~$K$). By default, we apply LoRA to the last $6$ encoder blocks.}
\vspace{-0.7em}
\label{tab:ablation_losses}
\footnotesize
\setlength{\tabcolsep}{10pt}
\begin{tabular}{lcccccccc}
\toprule
 & \multicolumn{3}{c}{\textbf{2-View Pose (AUC@$20^\circ\uparrow$)}} & \multicolumn{4}{c}{\textbf{10-View Relative Pose (RPA@$5^\circ\uparrow$)}} & \textbf{Depth (AbsRel$\downarrow$)} \\
\cmidrule(lr){2-4} \cmidrule(lr){5-8} \cmidrule(lr){9-9}
LoRA & RE10K & ACID & ScanNet-1500 & DL3DV & ScanNet++ & 7-Scenes & ScanNetv2 & NYUv2 \\
\midrule
\ding{55} & $68.6^\dagger$ & $48.9$ & $50.3^\dagger$ & $69.1^\dagger$ & $20.0$ & $53.1$ & $\mathbf{37.4}^\dagger$ & $0.120$ \\
\ding{51} & $\mathbf{69.4}^\dagger$ & $\mathbf{51.1}$ & $\mathbf{50.9}^\dagger$ & $\mathbf{69.3}^\dagger$ & $\mathbf{22.9}$ & $\mathbf{55.6}$ & $37.2^\dagger$ & $\mathbf{0.112}$ \\
\bottomrule
\end{tabular}
\vspace{-0.7em}
\end{table*}

\parag{Backbone LoRA adaptation.}
Pretrained DINOv3 features capture strong 2D semantics, but they are not trained for fine 3D geometry. In \cref{tab:ablation_losses}, keeping the encoder fully frozen degrades both camera pose and zero-shot depth across most benchmarks, whereas adding lightweight rank-$16$ LoRA adapters to the last six blocks improves both while preserving general 2D priors in the earlier frozen layers.

%% file: sections/supp_G_additional_studies.tex
\section{Additional Analysis}
\label{app:additional_studies}
In this section, we investigate two questions on how student distillation denoises imperfect geometry from the multi-view teacher and where robustness limits lie:
\begin{enumerate}[leftmargin=1.5em,itemsep=2pt,topsep=3pt]
    \item \emph{Why does a student trained on noisy BA pseudo-labels surpass its teacher instead of memorizing errors?} (\cref{app:additional:two_stage})
    \item \emph{How sparse or noisy can the initial teacher labels be while student training and the Stage~II refresh still succeed?} (\cref{app:ablations:min_sup})
\end{enumerate}

\subsection{Why Does the Student Surpass Its Teacher?}
\label{app:additional:two_stage}

Uncalibrated BA pseudo-labels inevitably contain pose, focal, and depth errors, yet our student consistently surpasses its teacher (\cref{sec:exp:student_vs_teacher}). To study this systematically, we inject controlled errors into the teacher and measure how much the student copies during training.

\parag{Experimental setup.}
Starting from unperturbed $16$-frame Stage~I teacher labels on ScanNet clips, we perturb the relative pose of each frame pair \textit{independently} by $8.5^\circ$ to create noisy pairwise targets. Alongside this pose perturbation, we jointly perturb camera translation and smooth log-depth and reproject per pair so each two-view target remains internally reprojection-consistent. 

Such independent noise naturally mixes an \textit{inconsistent} component, where pairwise poses contradict one another around multi-view loops, and a \textit{3D-consistent} component that remains compatible with globally shifted camera poses. Letting $\xi$ denote the vector of pairwise pose errors across all pairs in a clip, we split $\xi$ orthogonally via combinatorial Hodge decomposition on the $16$-frame pose graph~\cite{jiang2011hodge} into a contradictory (cyclic) component $\xi_{\mathrm{contra}}$ and a globally consistent (curl-free) component $\xi_{\mathrm{consis}}$.

Let $y$ denote the student's corresponding prediction error relative to the unperturbed Stage~I teacher labels. To measure how much of an error component $x$ the student copies, we define the \textit{error copy share} of $x$ as the linear projection slope of $y$ onto $x$:
\begin{equation}
\beta(x) = \frac{\langle x, y \rangle}{\|x\|_2^2},
\label{eq:copy_share}
\end{equation}
where $\beta(x) = 1$ corresponds to full memorization and $\beta(x) = 0$ to complete denoising. Evaluating \cref{eq:copy_share} at $x = \xi_{\mathrm{contra}}$ and $x = \xi_{\mathrm{consis}}$ yields the contradictory and consistent copy shares $\beta_{\mathrm{contra}}$ and $\beta_{\mathrm{consis}}$, respectively.

\begin{figure}[!t]
\centering
\includegraphics[width=0.85\columnwidth]{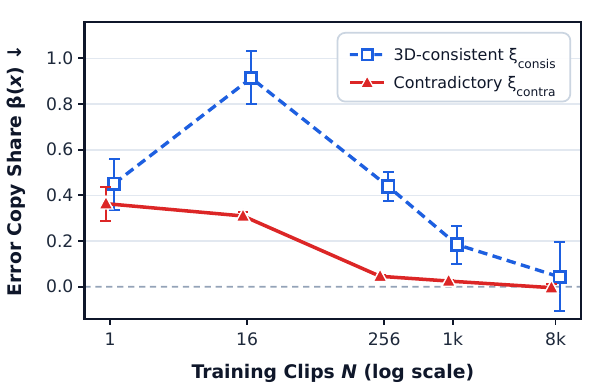}
\vspace{-0.6em}
\caption{\textbf{Error elimination across training clip count $N$.} Under $8.5^\circ$ independent pairwise pose noise on $16$-frame ScanNet clips, we plot the student's error copy share $\beta(x)$ for the contradictory ($\xi_{\mathrm{contra}}$) and 3D-consistent ($\xi_{\mathrm{consis}}$) components.}
\label{fig:two_stage_filtering}
\vspace{-0.5em}
\end{figure}

\parag{Observations and analysis.}
As shown in \cref{fig:two_stage_filtering}, the two error components follow distinct elimination dynamics as training scales. Because training uses only a subset of pairs per clip while Hodge evaluation scores all clip pairs, at a single clip ($N{=}1$) the student memorizes the seen pairs like a lookup table without propagating shifts to unseen pairs ($\beta_{\mathrm{consis}} = 0.45$, $\beta_{\mathrm{contra}} = 0.36$). By $N{=}16$, shared per-frame features instead learn coherent per-camera shifts that propagate across all clip pairs ($\beta_{\mathrm{consis}} = 0.91$) while resisting conflicting loop errors, driving $\beta_{\mathrm{contra}}$ near zero by $N{=}256$ ($0.05$, ${\sim}10\times$ below $\beta_{\mathrm{consis}}$).

As training scales further ($N{=}16 \to 8{,}192$), sharing a single network across diverse scenes forces it to learn generalizable 3D geometry from appearance rather than memorizing per-clip camera shifts, steadily driving $\beta_{\mathrm{consis}}$ toward zero ($0.04$ at $N{=}8{,}192$). Because our teacher globally optimizes each clip via bundle adjustment, real BA pseudo-labels satisfy loop closure by construction and contain only 3D-consistent errors, which likewise average out across scenes once training scales to thousands of clips.

\begin{table}[!t]
\centering
\caption{\textbf{Denoising BA labels on ScanNet training clips.} We report depth AbsRel on $512$ ScanNet \textbf{training} clips ($9{,}216$ pairs) against 3D ground truth (\textbf{Depth vs.\ GT}$\downarrow$, over BA-tracked pixels and all valid pixels) and against the Stage~I BA training labels (\textbf{Diff.\ vs.\ BA}, over BA-tracked pixels).}
\vspace{-0.6em}
\label{tab:non_memorization}
\footnotesize
\setlength{\tabcolsep}{8pt}
\resizebox{0.85\columnwidth}{!}{%
\begin{tabular}{lccc}
\toprule
 & \multicolumn{2}{c}{\textbf{Depth vs.\ GT$\downarrow$}} & \textbf{Diff.\ vs.\ BA} \\
\cmidrule(lr){2-3} \cmidrule(lr){4-4}
Method / Step & Tracked & All & Tracked \\
\midrule
Training BA labels & $0.1029$ & --- & $0.0000$ \\
SSUP3R (step $0$) & $0.2043$ & $0.2197$ & $0.2254$ \\
SSUP3R (step $4$k) & $0.0649$ & $0.0720$ & $0.1122$ \\
SSUP3R (step $12$k) & $0.0599$ & $0.0682$ & $0.1061$ \\
SSUP3R (step $16$k) & $0.0588$ & $\mathbf{0.0671}$ & $0.1053$ \\
SSUP3R (step $24$k) & $\mathbf{0.0584}$ & $\mathbf{0.0671}$ & $0.1044$ \\
\bottomrule
\end{tabular}}
\vspace{-0.5em}
\end{table}

\parag{Denoising on training clips.}
To verify that the student does not overfit to noise in its BA supervision, we evaluate directly on $512$ ScanNet \textbf{training} clips (\cref{tab:non_memorization}). Rather than driving discrepancy against the noisy BA targets (\textbf{Diff.\ vs.\ BA}) toward zero, training cuts tracked-depth error against 3D ground truth to $0.0588$ AbsRel at $16$k steps ($43\%$ below the $0.1029$ BA labels) while remaining ${\sim}0.105$ AbsRel away from those noisy targets through $24$k steps.

\begin{table}[!t]
\centering
\caption{\textbf{Correspondence smoothness on ScanNet clips.} We report correspondence Dirichlet energy and spatial Jacobian orientation flip rate across all pairs and wide-baseline ($\ge 30^\circ$) pairs. SSUP3R rows evaluate correspondences from the \textit{XMatch Head}.}
\vspace{-0.6em}
\label{tab:corr_smoothness}
\footnotesize
\setlength{\tabcolsep}{6pt}
\resizebox{\columnwidth}{!}{%
\begin{tabular}{lcccc}
\toprule
 & \multicolumn{2}{c}{\textbf{All Pairs}} & \multicolumn{2}{c}{\textbf{Wide ($\ge 30^\circ$)}} \\
\cmidrule(lr){2-3} \cmidrule(lr){4-5}
Method & Dirichlet$\downarrow$ & Jac.\ Flip$\downarrow$ & Dirichlet$\downarrow$ & Jac.\ Flip$\downarrow$ \\
\midrule
RGB-D GT (ref.) & $\phantom{00}0.69$ & $\phantom{0}0.30\%$ & $\phantom{00}1.89$ & $\phantom{0}0.86\%$ \\
DINOv3 MNN & $116.95$ & $15.07\%$ & $425.40$ & $29.99\%$ \\
SSUP3R (step $0$) & $\phantom{00}3.11$ & $\phantom{0}2.90\%$ & $\phantom{0}16.69$ & $\phantom{0}3.44\%$ \\
SSUP3R (step $2$k) & $\phantom{00}0.34$ & $\phantom{0}0.23\%$ & $\phantom{00}1.15$ & $\phantom{0}0.30\%$ \\
SSUP3R (step $16$k) & $\mathbf{\phantom{00}0.18}$ & $\mathbf{\phantom{0}0.016\%}$ & $\mathbf{\phantom{00}0.39}$ & $\mathbf{\phantom{0}0.032\%}$ \\
\bottomrule
\end{tabular}}
\vspace{-0.5em}
\end{table}

\begin{table*}[!t]
\centering
\caption{\textbf{Robustness to minimal and noisy teacher labels.} \textbf{Left:} Stage~I teacher quality $\to$ Stage~II teacher quality on certified clip pairs ($512$ ScanNet clips) after bundle-adjustment refresh using each student's \textit{XMatch} correspondences, where Corr $>16$\,px reports the percentage of correspondences with error above $16$\,px. \textbf{Right:} Stage~I student evaluation (\textbf{bold} marks the best uncalibrated setting). $^\dagger$ denotes in-domain test scenes. Note that each teacher is evaluated on its own certified pairs and pixels, where Stage~I in A3/A4 is averaged over fewer, easier subsets (\cref{tab:ablation_teacher_frontend}) than dense Stage~II.}
\vspace{-0.7em}
\label{tab:min_supervision}
\small
\setlength{\tabcolsep}{3.5pt}
\resizebox{\textwidth}{!}{%
\begin{tabular}{llccccccccccc}
\toprule
 & & \multicolumn{5}{c}{\textbf{Teacher ($\text{Stage~I} \to \text{Stage~II}$)}} & \multicolumn{6}{c}{\textbf{Student (Stage~I)}} \\
\cmidrule(lr){3-7} \cmidrule(lr){8-13}
 & & & & & & & \shortstack{\textbf{2-View Pose}\\\textbf{(AUC@$20^\circ\uparrow$)}} & \multicolumn{4}{c}{\shortstack{\textbf{10-View Relative Pose}\\\textbf{(RPA@$5^\circ\uparrow$)}}} & \shortstack{\textbf{Depth}\\\textbf{(AbsRel$\downarrow$)}} \\
\cmidrule(lr){8-8} \cmidrule(lr){9-12} \cmidrule(lr){13-13}
Exp. & Stage~I Teacher Setting & \shortstack{Tracked Px\\($\%$)$\uparrow$} & \shortstack{BA Pose\\AUC@$20^\circ\uparrow$} & \shortstack{BA Depth\\AbsRel$\downarrow$} & \shortstack{Corr $>16$\,px\\($\%$)$\downarrow$} & \shortstack{Focal Err\\($\%$)$\downarrow$} & SN-1500 & DL3DV & ScanNet++ & 7-Scenes & RE10K & NYUv2 \\
\midrule
\multicolumn{13}{l}{\emph{Oracle 3D GT references (6k)}} \\
\textsf{G1} & RGB-D GT ($28.6\%$ BA mask) & --- & --- & --- & --- & --- & $54.5^\dagger$ & $72.0$ & $25.4$ & $61.1$ & $74.4$ & $0.077$ \\
\textsf{G2} & RGB-D GT ($100\%$ dense) & --- & --- & --- & --- & --- & $55.1^\dagger$ & $72.3$ & $22.4$ & $61.7$ & $77.5$ & $0.076$ \\
\midrule
\textsf{\textbf{Default}} & \textbf{DINOv3 + BA} & $28.6 \to 32.2$ & $49.3 \to 65.5$ & $0.112 \to 0.079$ & $12.6 \to 8.2$ & $3.4 \to \mathbf{2.3}$ & $51.8^\dagger$ & $73.2$ & $\mathbf{32.9}$ & $57.4$ & $78.2$ & $0.125$ \\
\midrule
\multicolumn{13}{l}{\emph{Minimal teacher supervision}} \\
\textsf{A1} & $10\%$ random tracks & $\phantom{0}4.5 \to 31.7$ & $49.3 \to 64.3$ & $0.111 \to 0.080$ & $10.4 \to 8.4$ & $3.4 \to 2.6$ & $49.0^\dagger$ & $72.5$ & $26.3$ & $56.8$ & $\mathbf{82.8}$ & $0.121$ \\
\textsf{A2} & $1\%$ tracks ($0.5\%$ px) & $\phantom{0}0.5 \to 31.4$ & $49.3 \to 63.6$ & $0.113 \to 0.084$ & $10.9 \to 8.6$ & $3.4 \to 2.7$ & $45.9^\dagger$ & $67.8$ & $24.4$ & $54.8$ & $78.7$ & $0.117$ \\
\textsf{A3} & COLMAP 4.0.4 & $\phantom{0}1.5 \to 30.6$ & $66.7 \to 64.7$ & $0.048 \to 0.077$ & $\phantom{0}2.9 \to 8.8$ & $3.7 \to 2.4$ & $52.4^\dagger$ & $69.5$ & $28.6$ & $57.3$ & $77.8$ & $0.121$ \\
\textsf{A4} & RootSIFT + BA & $13.6 \to 31.5$ & $57.1 \to \mathbf{66.3}$ & $0.064 \to \mathbf{0.076}$ & $\phantom{0}6.4 \to 8.3$ & $2.8 \to \mathbf{2.3}$ & $\mathbf{53.2}^\dagger$ & $72.9$ & $28.6$ & $\mathbf{57.5}$ & $80.6$ & $\mathbf{0.098}$ \\
\midrule
\multicolumn{13}{l}{\emph{Noisy teacher supervision}} \\
\textsf{B} & Drop certification & $28.6 \to \mathbf{32.4}$ & $45.2 \to 65.3$ & $0.112 \to 0.079$ & $11.2 \to \mathbf{8.1}$ & $3.4 \to 2.5$ & $51.3^\dagger$ & $\mathbf{74.3}$ & $31.0$ & $57.4$ & $81.2$ & $0.128$ \\
\textsf{C1} & $25\%$ 3D outliers & $27.4 \to 31.6$ & $49.3 \to 63.4$ & $0.210 \to 0.082$ & $34.8 \to 8.7$ & $3.4 \to 2.6$ & $43.6^\dagger$ & $56.4$ & $16.8$ & $51.0$ & $77.3$ & $0.136$ \\
\textsf{C2} & $50\%$ 3D outliers & $25.9 \to 30.7$ & $49.3 \to 59.6$ & $0.284 \to 0.086$ & $57.8 \to 9.5$ & $3.4 \to 2.6$ & $36.6^\dagger$ & $45.4$ & $11.6$ & $36.0$ & $75.8$ & $0.169$ \\
\textsf{D} & Focal length noise & $28.5 \to 28.9$ & $45.8 \to 53.4$ & $0.116 \to 0.099$ & $47.6 \to 11.8$ & $13.5 \to 3.5$ & $37.6^\dagger$ & $51.4$ & $10.5$ & $44.4$ & $64.4$ & $0.121$ \\
\textsf{E1} & $2\times$ pose + 3D noise & $25.4 \to 25.8$ & $28.5 \to 44.3$ & $0.220 \to 0.129$ & $93.2 \to 18.2$ & $3.4 \to 3.4$ & $28.6^\dagger$ & $24.7$ & $\phantom{0}4.0$ & $16.5$ & $51.0$ & $0.145$ \\
\textsf{E2} & $4\times$ pose + 3D noise & $22.4 \to 24.8$ & $11.1 \to 49.4$ & $0.435 \to 0.114$ & $98.5 \to 14.4$ & $3.4 \to 3.5$ & $21.4^\dagger$ & $33.0$ & $\phantom{0}4.3$ & $21.6$ & $63.0$ & $0.160$ \\
\bottomrule
\end{tabular}}
\vspace{-0.5em}
\end{table*}

\parag{Correspondence smoothness.}
To further analyze how the student denoises raw 2D correspondences, we evaluate the correspondence grid across $80$ held-out ScanNet clips using two spatial regularity metrics: \textit{Dirichlet energy}~\cite{pinkall1993computing}, which quantifies spatial roughness across neighboring matches, and \textit{spatial Jacobian flip rate}~\cite{lipman2012bounded}, the percentage of grid cells where neighboring matches cross over each other in the target view.

As shown in \cref{tab:corr_smoothness}, frozen DINOv3 mutual nearest-neighbor matching (DINOv3 MNN) exhibits high spatial roughness and frequent local folds, especially on wide ($\ge 30^\circ$) baselines, owing to jumps across repetitive indoor regions. In contrast, even at initialization (step~$0$), \textit{XMatch}'s soft-argmax pooling averages ambiguous matching peaks rather than making hard discrete jumps. As training proceeds, geometric distillation (steps~$2$k to $16$k) produces a smooth, order-preserving correspondence field that eliminates nearly all spatial flips, surpassing even raw RGB-D reprojections, which contain sensor noise and depth-boundary artifacts. 

\subsection{How Sparse or Noisy Can Supervision Be?}
\label{app:ablations:min_sup}

A natural question is whether bootstrapping relies on dense, clean initial DINOv3 supervision, or still succeeds when teacher labels are heavily thinned, classical, uncertified, or corrupted.

\parag{Experimental setup.}
We train {$11$} matched 6k-step ViT-L students on uncalibrated ScanNet clips across the Default baseline and two groups of modified Stage~I teachers (\cref{tab:min_supervision}), alongside two matched oracle 3D RGB-D ground-truth references supervised on either the $28.6\%$ BA tracked-pixel mask (G1) or $100\%$ dense pixels (G2).
Under \textit{minimal teacher supervision}, we randomly subsample teacher tracks down to $10\%$ (A1) and $1\%$ (A2), {or use sparser classical pipelines (COLMAP~4.0.4 in A3 and RootSIFT+BA in A4)}. 
Under \textit{noisy teacher supervision}, we drop camera and pair certification (B), replace teacher 3D points with random outliers (C1, C2), inject random per-clip focal length noise (D, $13.5\%$ median focal error), and corrupt camera poses and 3D tracks simultaneously (E1, E2). For every setting, we evaluate both the 6k-step Stage~I student and the refreshed Stage~II teacher obtained by running bundle adjustment with that student's \textit{XMatch} correspondences (without training a Stage~II student).

\parag{Robustness to minimal teacher supervision.}
In settings A1 and A2, extreme track thinning causes some degradation rather than a complete failure. Retaining $10\%$ of tracks (A1) keeps Stage~I student performance close to the default model on most benchmarks, while retaining $1\%$ (A2) weakens pose but preserves strong zero-shot NYUv2 depth ($0.117$ AbsRel). Across both sparse regimes, a single Stage~II BA refresh restores dense teacher labels matching the default pipeline, substantially expanding A2 pixel coverage ($0.5\% \to 31.4\%$).

Replacing DINOv3 with sparser classical teachers (A3, A4) likewise yields competitive Stage~I students and recovers full track density after a single refresh.

Finally, comparing the oracle references G1 and G2 first confirms that sparse ground-truth supervision on the $28.6\%$ BA tracked-pixel mask matches $100\%$ dense RGB-D supervision across pose and depth.

\parag{Robustness to noisy teacher supervision.}
Across settings B--D, the pipeline remains robust to uncertified pairs, 3D outliers, and focal length noise. Specifically, although allowing uncertified pairs (B) lowers initial teacher BA pose ($45.2$ vs.\ $49.3$), the Stage~I student stays close to the default model and recovers after one refresh. Under $25\%$--$50\%$ random 3D outliers (C1, C2), Stage~I pose degrades, yet \textit{XMatch} retains usable correspondences, allowing a single refresh to reduce large correspondence errors and teacher depth error. Under per-clip focal length noise (D), the refreshed teacher BA restores focal accuracy ($13.5\% \to 3.5\%$) and cuts correspondence errors fourfold.

By contrast, corrupting camera poses and 3D tracks simultaneously (E1, E2) collapses Stage~I correspondences and downstream pose across both two- and ten-view benchmarks. Although E2 slightly outperforms E1 on several metrics, neither recovers to the refreshed default. These results show that effective bootstrapping requires a core of mutually consistent multi-view correspondences and breaks down under simultaneous pose and 3D corruption.

%% file: sections/supp_D_qualitative.tex
\section{Additional Qualitative Results}
\label{app:qualitative}

Complementing \cref{fig:pose_qual,fig:qualitative}, we compare SSUP3R on camera pose and 3D reconstruction against classical RootSIFT~\cite{arandjelovic2012rootsift} with self-calibrating BA, as well as rendering-based E-RayZer~\cite{zhao2026erayzer} and NAS3R~\cite{huang2026nas3r}, while also illustrating failure modes on dynamic scenes. All methods run without 3D ground truth or known intrinsics $K$.

\subsection{Uncalibrated Pose and 3D Reconstruction}
\label{app:qualitative:reconstructions}

\begin{figure*}[!t]
\centering
\includegraphics[width=\textwidth,clip]{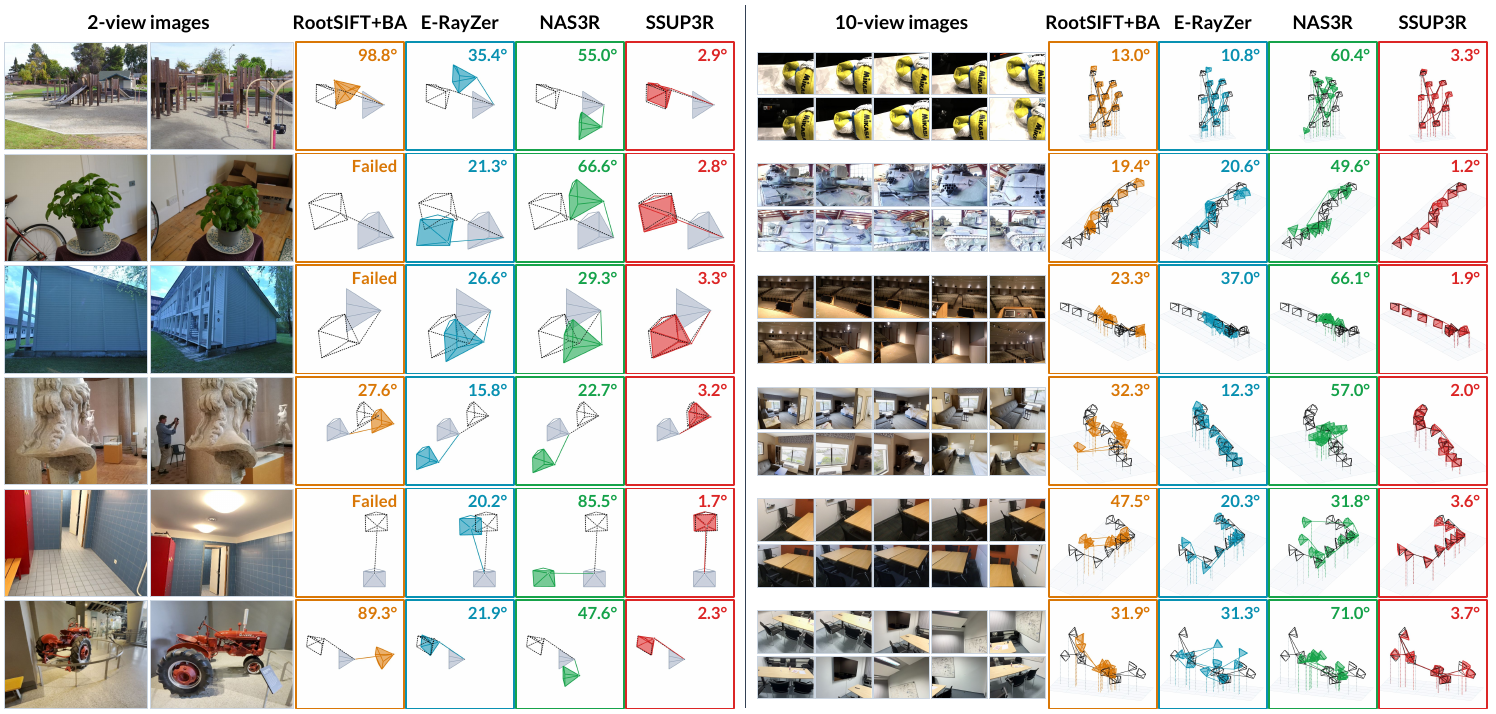}
\vspace{-1.4em}
\caption{\textbf{Uncalibrated camera pose on two-view pairs (left) and ten-view sequences (right).} Ground-truth cameras are shown in black, and corner values report $\max(\text{R-err}, \text{t-err})$ (\textsf{Failed} denotes too few inliers for registration). All scenes are disjoint from \cref{fig:pose_qual}.}
\label{fig:supp_pose_qual}
\vspace{-0.4em}
\end{figure*}

\begin{figure*}[!t]
\centering
\includegraphics[width=\textwidth,clip]{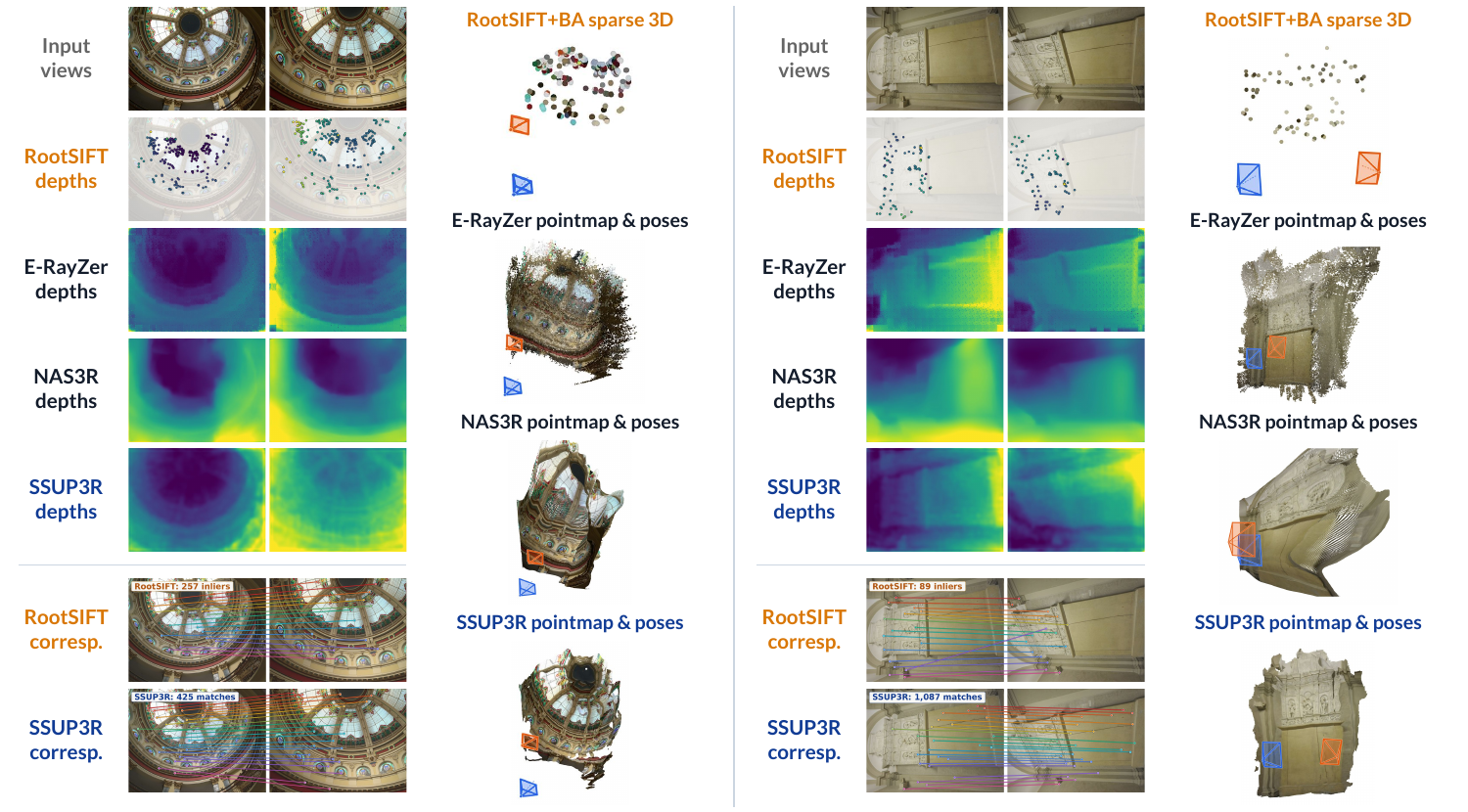}
\vspace{-1.4em}
\caption{\textbf{Uncalibrated two-view depth, correspondences, and 3D pointmaps.} RootSIFT recovers only sparse matches and 3D points, and rendering-based baselines produce blurred depth and distorted surfaces, whereas SSUP3R yields dense correspondences, sharp depth, and coherent 3D geometry.}
\label{fig:supp_qual_2v}
\vspace{-0.4em}
\end{figure*}

\begin{figure*}[!t]
\centering
\includegraphics[width=\textwidth,clip]{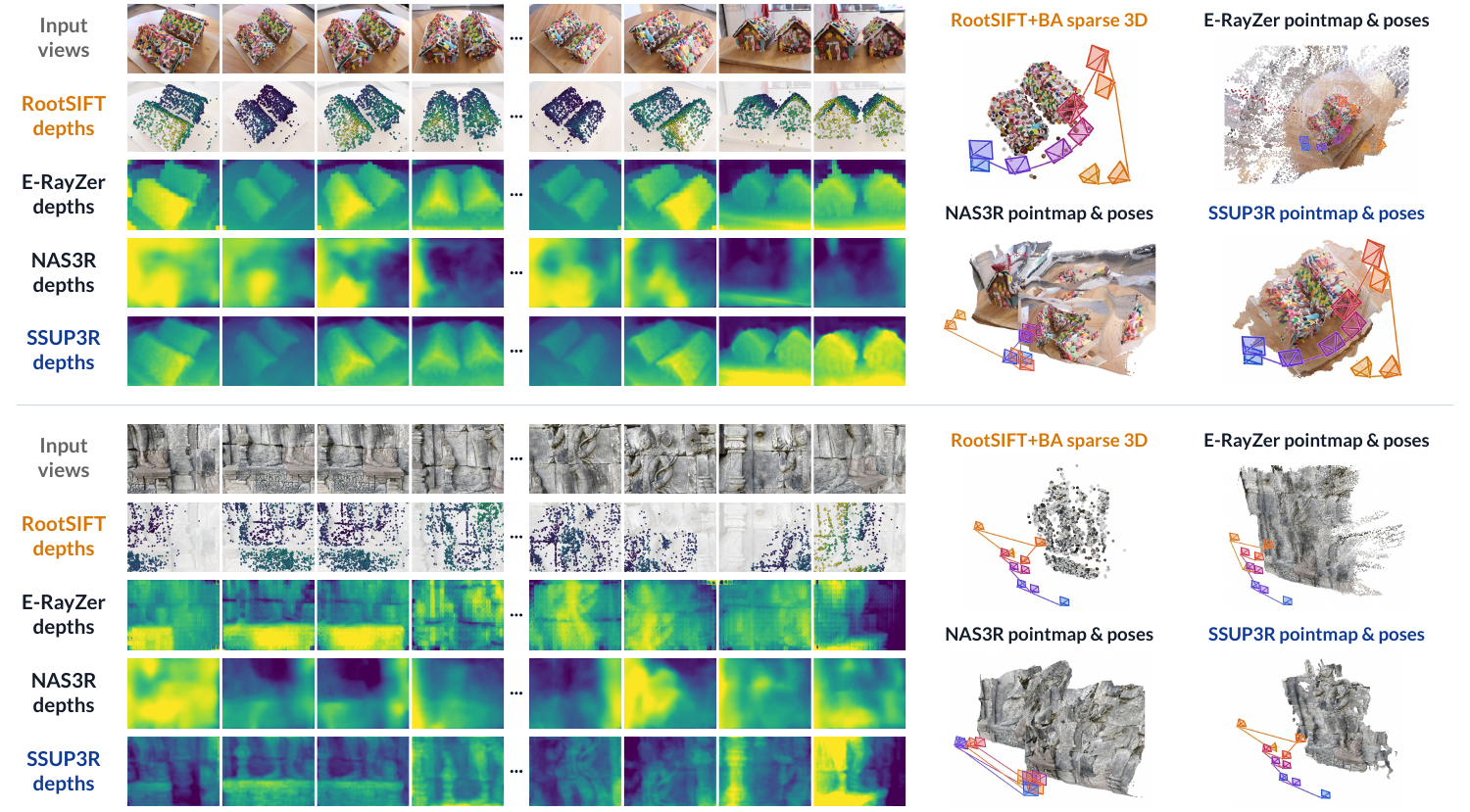}
\vspace{-1.4em}
\caption{\textbf{Uncalibrated ten-view depth and 3D pointmaps} (eight of ten views shown). SSUP3R reconstructs sharp per-view depth, complete 3D geometry, and a consistent camera trajectory.}
\label{fig:supp_qual_10v}
\vspace{-0.9em}
\end{figure*}

\begin{figure*}[!t]
\centering
\includegraphics[width=\textwidth,clip]{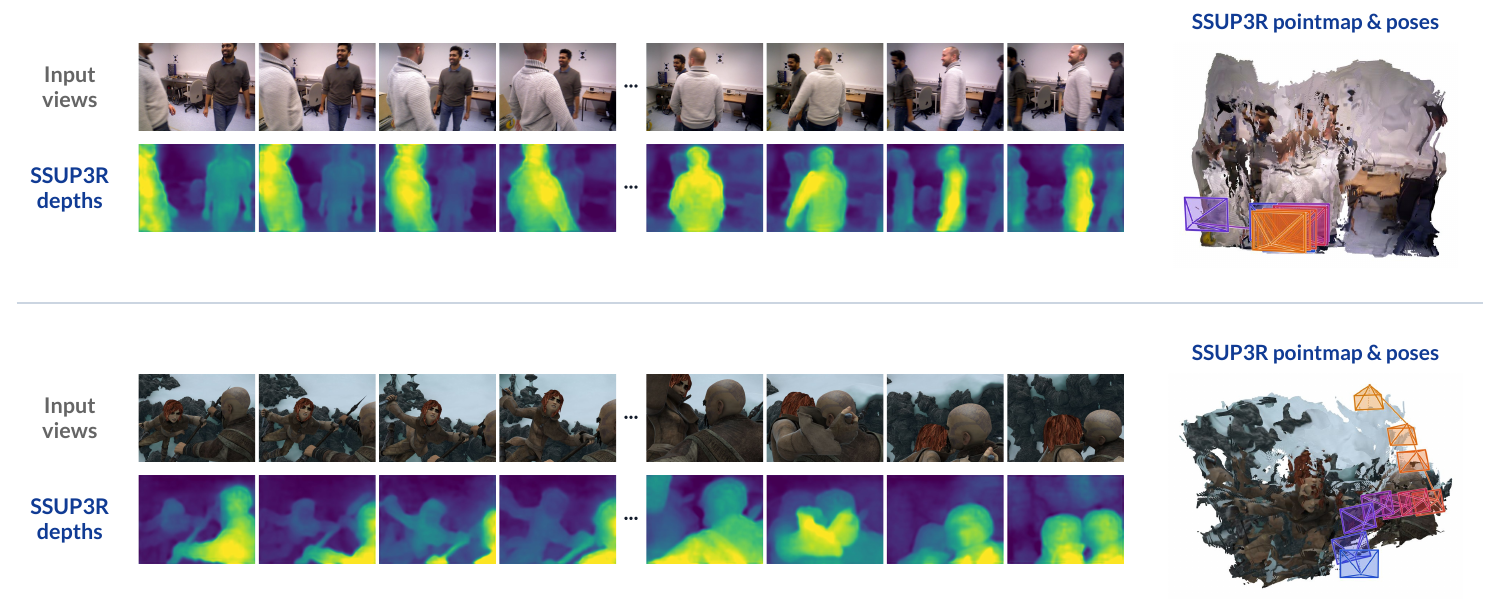}
\vspace{-1.4em}
\caption{\textbf{Failure mode on dynamic scenes} (Bonn~\cite{palazzolo2019bonn}, top; Sintel~\cite{butler2012sintel}, bottom; eight of ten views shown). Per-view depth remains sharp, but static multi-view fusion duplicates moving actors in 3D and biases camera poses.}
\label{fig:supp_failure_dynamic}
\vspace{-0.9em}
\end{figure*}

\parag{Camera pose.}
As shown in \cref{fig:supp_pose_qual}, classical keypoint matching often fails to register wide-baseline pairs with repetitive or low-texture content, while rendering-based models frequently invert camera heading or drift along ten-view trajectories. SSUP3R recovers accurate poses in both settings.

\parag{Dense 3D reconstruction.}
\Cref{fig:supp_qual_2v,fig:supp_qual_10v} show that RootSIFT+BA triangulates only isolated high-contrast points, whereas rendering-based baselines produce dense yet blurred or distorted geometry. Distilled from certified BA tracks, SSUP3R predicts dense two-view correspondences, sharp depth boundaries, and coherent 3D surfaces across two- and ten-view settings.

\subsection{Failure Modes}
\label{app:qualitative:limitations}

Both the teacher and test-time bundle adjustment assume a rigid scene. As shown in \cref{fig:supp_failure_dynamic}, feed-forward depth still transfers well to moving people and characters, consistent with \cref{tab:depth22}. However, fusing per-view pointmaps under a static-scene assumption duplicates moving objects in 3D, and camera poses become biased when dynamic motion dominates the frame.